\documentclass[11pt]{article}
\usepackage[preprint]{acl}
\usepackage{times}
\usepackage{latexsym}
\usepackage[T1]{fontenc}
\usepackage[utf8]{inputenc}
\usepackage{microtype}
\usepackage{graphicx}
\usepackage{amsmath}
\usepackage{amssymb}
\usepackage{booktabs}
\usepackage{xcolor}
\usepackage{url}
\usepackage{algorithm}
\usepackage{algorithmic}
\usepackage{placeins}

\IfFileExists{inconsolata.sty}{\usepackage{inconsolata}}{}
\IfFileExists{multirow.sty}{\usepackage{multirow}}{}

\title{CASS: Critical-Path-Aware Scheduling for Self-Speculative Decoding in Looped Language Models}
\author{Xinpei Gao \\
  University of Science and Technology of China (USTC)}
\hypersetup{
  pdftitle={CASS: Critical-Path-Aware Scheduling for Self-Speculative Decoding in Looped Language Models},
  pdfauthor={Xinpei Gao}
}

\begin{document}
\maketitle

\begin{abstract}
Looped language models scale effective depth and latent reasoning by reusing shared Transformer blocks, but sequential per-token recurrence severely bottlenecks autoregressive decoding. Self-speculative decoding pipelines candidate tokens across positions and depths; however, indiscriminately expanding execution batches wastes compute on rejected branches and inflates per-step latency. We propose \textbf{CASS} (\textit{Critical-Path-Aware Scheduling for Self-Speculative Decoding}), an online framework that couples feedback-driven candidate lifecycle management with cost-aware speculative allocation. Across calls, CASS preserves cached hidden and KV states via reversible subtree pausing and defers suffix retrieval to the next executable main chain. Within each call, it bundles candidates with causal prerequisite ancestors and maximizes a one-step critical-path surrogate against marginal GPU latency. Under causal closure, this surrogate benefit reduces exactly to node-additive terminal probability mass, enabling fast joint batch selection priced by profiled Pre, Core, and Coda CUDA Graph costs. Across five checkpoints from two looped model families, CASS achieves $2.64\times$--$6.48\times$ speedups over full-depth AR on RTX 4090, outperforming the fastest competing method by 4.8\%--18.1\% across all ten evaluation panels. In controlled comparisons with maximum-width execution, CASS reduces recurrent computation by 37.9\%--40.9\% while improving throughput across all four model--GPU settings. On RTX A6000, CASS reaches $7.15\times$ speedup over AR on the Main Suite.
\end{abstract}

\section{Introduction}
\label{sec:intro}

Looped language models increase effective depth by reusing Transformer blocks
\citep{ouro2026,huginn2025}, but sequential recurrence limits autoregressive
decoding speed. Self-speculative methods pipeline candidate tokens across
positions and depths using intermediate predictions. Recent systems expand
cross-token execution, candidate trees, and state reuse
\citep{loopspec2026,wavefront2026,loopahead2026,loopfill2026,loopskim2026,copyloop2026}.
Their throughput depends on which candidate states remain available and how
computation is allocated at each call.

\begin{figure*}[t]
  \centering
  \includegraphics[width=\textwidth]{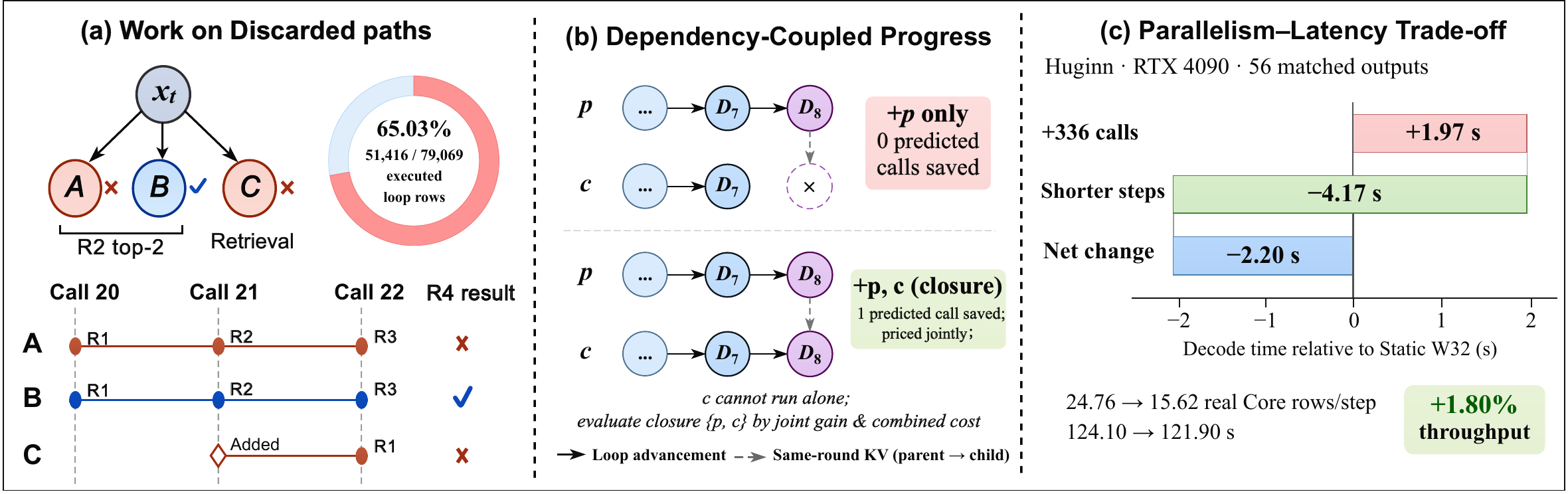}
  \caption{Three bottlenecks motivating critical-path-aware scheduling in
  recurrent self-speculative decoding. (a)~Path uncertainty: speculative
  rows executed on candidates ultimately rejected at full depth (32 LoopFill
  traces). (b)~Causal coupling: same-depth parent--child dependencies in
  Huginn require evaluating and advancing the dependency closure $\{p, c\}$
  jointly by its combined benefit and cost. (c)~Parallelism--latency
  trade-off: decode-time decomposition relative to static wide-batch execution
  (W32) on 56 token-matched Huginn requests (RTX 4090).}
  \label{fig:teaser}
\end{figure*}

Three factors prevent greater parallelism from translating directly into
faster decoding. First, uncertain candidates waste work
(Figure~\ref{fig:teaser}(a)). When full-depth verification overturns an
intermediate prediction, computation on the rejected branch is discarded.
Across 32 representative LoopFill traces, \textbf{65.03\%} of executed rows
(51,416 of 79,069) belong to ultimately rejected branches.

Second, advancing a candidate path requires coordinating its bottlenecks and
causal prerequisites (Figure~\ref{fig:teaser}(b)). Consider a given candidate
path containing a parent $p$ and child $c$, both at recurrent depth seven.
Advancing $c$ to round eight requires $p$'s round-eight KV states. Advancing $p$
alone leaves $c$ as a bottleneck; advancing them together can bring the path's
verification one call earlier. The scheduler must therefore evaluate the
dependency-closed batch $\{p,c\}$ by its joint waiting-time benefit and
execution cost.

Third, batch width affects per-call latency (Figure~\ref{fig:teaser}(c)).
On 56 token-matched Huginn requests on RTX 4090, selective scheduling executes
\textbf{336 more serial calls} than Static W32 yet improves throughput by
\textbf{1.80\%}. Executing additional speculative candidates is worthwhile only
when the expected reduction in future waiting time outweighs the marginal cost
of expanding the current batch.

These observations raise a central question: given a tree of speculative
candidates, how should we balance the increased per-call latency of larger
batches against the potential to commit more tokens over the same number of
calls?

To address this question, we propose \textbf{CASS} (Critical-Path-Aware
Scheduling for Self-Speculative Decoding), an online framework for candidate
lifecycle management and speculative computation allocation. Across calls,
CASS reversibly pauses unsupported subtrees while preserving hidden states and
KV caches, and defers suffix retrieval until the next executable main chain is
established. Within each call, it selects dependency-closed augmentations to the
mandatory main-chain batch by maximizing estimated net benefit. Waiting-time
savings are computed from the terminal probability mass of paths whose
predicted completion advances by one call. Marginal CUDA Graph costs are
profiled through three unified roles: \textbf{Pre} (initialization),
\textbf{Core} (recurrent computation), and \textbf{Coda} (readout).

Across five Ouro and Huginn checkpoints, CASS achieves the highest throughput on all ten RTX 4090 evaluation panels. Controlled experiments further isolate the effect of speculative allocation. On Ouro-1.4B and Huginn-3.5B, CASS improves throughput by 4.6\% and 8.0\% over main-chain-only execution, respectively. Compared with maximum-width execution, it eliminates 37.9\%--40.9\% of recurrent work while improving throughput on both GPUs.

Our contributions are threefold:
\begin{enumerate}
  \item \textbf{Critical-path-aware speculative allocation.} We formulate per-call scheduling as a joint optimization of expected verification progress and marginal execution cost. Under causal closure, the critical-path benefit admits a node-additive representation that enables efficient selection of dependency-coupled batches.
  \item \textbf{Online candidate and dependency management.} Our online
  algorithm coordinates reversible subtree pausing and deferred
  suffix retrieval across calls with dependency-closed joint batch construction
  within each call, enabling selective speculative execution under causal KV dependencies.
  \item \textbf{Role-based hardware cost modeling.} We introduce a unified
  Pre/Core/Coda abstraction for heterogeneous looped architectures and profile
  role-specific CUDA Graph latency curves to estimate the marginal execution
  cost of candidate batches, using bitmasks for efficient joint optimization.
\end{enumerate}

\section{Related Work}
\label{sec:related}

\textbf{Looped language models.} Universal Transformers
\citep{universal2019} and recent models such as Ouro \citep{ouro2026} and
Huginn \citep{huginn2025} decouple computational depth from parameter count
through weight sharing. Sequential recurrence motivates cross-token pipelining.

\textbf{Speculative and cost-aware decoding.} Speculative sampling
\citep{leviathan2023,chen2023}, Medusa \citep{medusa2024}, and EAGLE
\citep{eagle2024} use auxiliary drafters or heads. LayerSkip
\citep{layerskip2024} and Kangaroo \citep{kangaroo2024} self-speculate through
early exits or layer skipping; REST \citep{rest2023} and SuffixDecoding
\citep{suffixdecoding2024} retrieve draft suffixes. SpecInfer
\citep{specinfer2023}, Sequoia \citep{sequoia2024}, and Bastion
\citep{bastion2026} optimize draft structures using acceptance or path benefit
and hardware verification cost. These methods verify drafts through a fixed
stack of layers. Looped models instead advance heterogeneous-depth candidates
whose causal KV states evolve across recurrent calls, requiring dependency
closure and role-level cost modeling.

\textbf{Recurrent self-speculative decoding.} LoopSpec \citep{loopspec2026}
and WaveFront \citep{wavefront2026} pipeline positions and depths. LoopAhead
\citep{loopahead2026} introduces reversible branch pausing and KV reuse;
LoopFill \citep{loopfill2026} combines model proposals and suffix retrieval
with path-product row selection. LoopSkim \citep{loopskim2026} and CopyLoop
\citep{copyloop2026} refine candidate filtering and copy-chain execution.
PackLoop \citep{packloop2026} applies device-cost admission across concurrent
requests. CASS addresses single-request step-level allocation: it bundles
shared causal dependencies, derives node-additive waiting-time savings through
critical-set reduction, and prices merged batches using Pre, Core, and Coda
CUDA Graph costs.

\section{Problem Formulation}
\label{sec:problem}

Consider a looped language model that applies a shared recurrent block for
target depth $D$ per token and produces next-token predictions at readout
depths $\mathcal{D}_{\mathrm{read}}\subseteq\{1,\ldots,D\}$: intermediate
readouts propose or screen candidate continuations, while the full-depth readout
at depth $D$ commits the final output token. Recurrent self-speculative decoding
advances multiple candidate tokens at heterogeneous sequence positions and
recurrent depths within one forward call. At step $t$, retained candidates form
a tree $\mathcal{T}_t=(\mathcal{V}_t,\mathcal{E}_t)$ rooted at the latest
committed token, where $\mathcal{V}_t$ is the set of retained token nodes and
$\mathcal{E}_t$ contains directed edges from each parent to its candidate
successors. Each node $v\in\mathcal{V}_t$ tracks its token $x_v$, parent
$p(v)$, completed rounds $s_v\in\{0,\ldots,D\}$, and cached hidden and per-depth
KV states. Full-depth verification of a retained path enables direct reuse of its cached states.

At recurrent call $t$, the scheduler selects an execution batch
$S\subseteq\mathcal{V}_t$ whose nodes each advance by one round. Let
$S_0\subseteq\mathcal{V}_t$ denote the baseline main-chain batch along the
preferred continuation, $B_{\max}$ the extra-row budget beyond $S_0$, and
$W_{\max}^{(M)}$ the maximum real Core width for model $M$. The feasible batch
set $\mathcal{F}_t$ comprises subsets $S$ satisfying $S_0\subseteq S$,
$|S\setminus S_0|\le B_{\max}$, and $|S|\le W_{\max}^{(M)}$, where every
$v\in S$ is executable: unfinished ($s_v<D$), on an unpaused path, non-stop,
and causally ready (all causal ancestors already cache round $s_v+1$ KV states
or advance concurrently in $S$).

Let $\Pi_t$ partition the mutually exclusive terminal trajectories within the
current expansion horizon, with conditional probability $P_t(\pi)$
($\sum_{\pi\in\Pi_t}P_t(\pi)=1$) shared across all batches compared at step $t$.
Let $T_{\mathrm{future},t}(S,\pi)$ be the expected remaining wall-clock time
after call $t$ for $\pi$'s known prefix to complete full-depth verification
under a fixed continuation policy, and let
$\Delta C_{M,t}(S)=C_{M,t}^{\mathrm{cur}}(S)-C_{M,t}^{\mathrm{cur}}(S_0)$ be
the marginal current-step hardware latency on model $M$. The ideal per-step
allocation solves
\begin{equation}
  S_t^{\mathrm{ideal}}\in\operatorname*{arg\,max}_{S\in\mathcal{F}_t}
  \bigl[B_t^\star(S)-\Delta C_{M,t}(S)\bigr],
  \label{eq:ideal-alloc}
\end{equation}
where the ideal future latency benefit of $S$ over $S_0$ is
\begin{equation}
  \begin{split}
    B_t^\star(S)=\sum_{\pi\in\Pi_t}P_t(\pi)\bigl[&T_{\mathrm{future},t}(S_0,\pi)\\
    &-T_{\mathrm{future},t}(S,\pi)\bigr].
  \end{split}
  \label{eq:ideal-benefit}
\end{equation}

Evaluating $T_{\mathrm{future},t}$ exactly requires anticipating future readouts, candidate-tree updates, and scheduling decisions. CASS instead uses a one-step surrogate that estimates how advancing the current batch changes the predicted verification time of retained candidate paths. This formulation captures immediate progress on verification bottlenecks and admits an efficient exact reduction under causal closure.

\section{CASS: Critical-Path-Aware Scheduling}
\label{sec:cass}

\begin{figure*}[t]
  \centering
  \includegraphics[width=\textwidth]{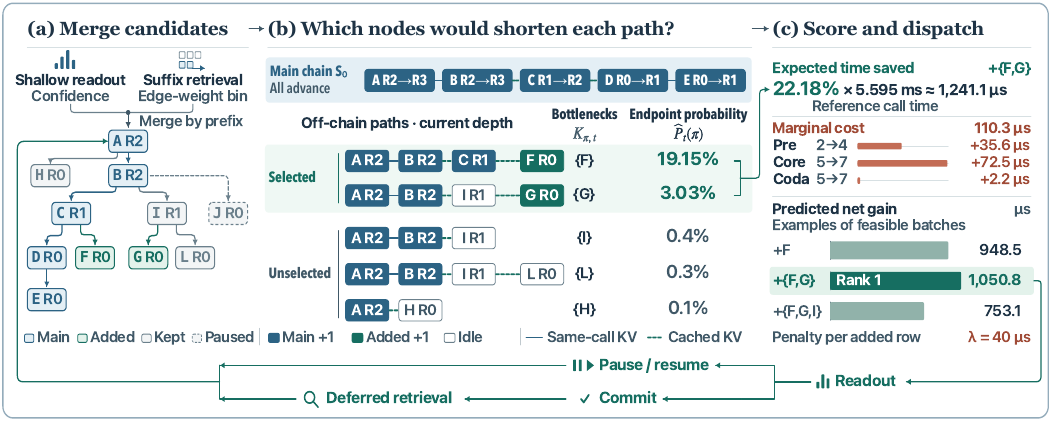}
  \caption{One CASS call on Ouro-1.4B. (a)~Readouts and suffix retrieval
  extend a shared tree. (b)~Additional rows advance a path by one call iff they
  cover its critical nodes left uncovered by $S_0$. (c)~CASS prices newly
  covered endpoint mass against marginal cost and penalty:
  $\{F,G\}$ covers 22.18\% and ranks first; $I$ does not offset its cost.
  Feedback pauses or resumes branches; full-depth verification commits and
  re-roots the tree before deferred retrieval.}
  \label{fig:overview}
\end{figure*}

CASS couples \textbf{cross-step candidate lifecycle management}
(Section~\ref{subsec:candidate}) with \textbf{step-level critical-path marginal
allocation} (Sections~\ref{subsec:closure}--\ref{subsec:cost});
Figure~\ref{fig:overview} illustrates a scheduling call on Ouro-1.4B.

\subsection{Feedback-Aware Candidate Management}
\label{subsec:candidate}

\textbf{Reversible candidate maintenance.} At proposal checkpoints, CASS merges
top-$k$ successor predictions into $\mathcal{T}_t$; subsequent screening
checkpoints update successor preferences and execution eligibility. Rather than
discarding branches unsupported by an intermediate screen, CASS pauses
their subtrees while retaining computed hidden states and KV caches within tree
capacity, enabling seamless resumption if deeper readouts restore support. When
tree size exceeds capacity, non-root nodes are pruned by the root-to-node
product of edge weights in $[0,1]$ (breaking ties in favor of earlier sequence
positions), ensuring ancestors never rank behind descendants and preserving
connectivity. This retention score governs finite tree capacity, whereas the
calibrated distribution in Section~\ref{subsec:benefit} governs execution
valuation.

\textbf{On-demand deferred suffix retrieval.} Using an anchor's causal prefix as
key, CASS retrieves matching suffix chains from the current context and
completed outputs, merging them parent-before-child. To avoid wasted lookups on
unverified branches, shallow proposal checkpoints only register pending
retrieval triggers. After verification, commitment, and re-rooting complete for
the current call, CASS fulfills eligible triggers along the
next executable main chain (deferring and coalescing root lookup across
multi-token commits).

\textbf{Continuous commitment and state reuse.} Upon full-depth root readout,
CASS commits confirmed tokens continuously via full-depth argmax along finished
roots until hitting an unfinished root, a stop token, or the length cap. A confirmed successor in $\mathcal{T}_t$ becomes the new root,
reusing all precomputed hidden states and KV caches in its subtree; otherwise, CASS creates a depth-$0$ root.

\subsection{Dependency-Closed Batch Construction}
\label{subsec:closure}

\textbf{Main-chain construction.} Starting from the current root, CASS follows
preferred successors (verified children for full-depth nodes, or highest-ranked
unpaused children from the latest readout for unfinished nodes), skipping
already full-depth nodes and
collecting unfinished, unpaused, non-stop, causally ready nodes into $S_0$ until
hitting a barrier or $W_{\max}^{(M)}$.

\textbf{Causal dependency closure.} Advancing node $v$ to round $s_v+1$ requires
all physical causal ancestors to hold round-$(s_v+1)$ KV states. Because each
node advances by at most one round per call only when its parent reaches at
least that depth, $\mathcal{T}_t$ maintains depth monotonicity
$s_{p(u)}\ge s_u$. Consequently, causal closures propagate in a single
sequence-order pass: if $v$ is the root or its parent is strictly deeper
($s_{p(v)}>s_v$), all ancestors already cache round $s_v+1$ and $A_t(v)=\{v\}$;
if $s_{p(v)}=s_v$ and $p(v)$ has a valid closure, $v$ inherits
$A_t(v)=\{v\}\cup A_t(p(v))$; otherwise $v$ waits. At execution time, in-batch
causal KV mapping stitches committed prefix slots with same-call ancestor slots
so child attention consumes newly computed ancestor KV states directly.

\textbf{Candidate batch construction.} Let $\mathcal{U}_t$ be the off-main-chain
nodes with valid closures. For any target subset $U\subseteq\mathcal{U}_t$, the
candidate batch is
\begin{equation}
  S(U)=S_0\cup\bigcup_{v\in U}A_t(v).
  \label{eq:batch}
\end{equation}
Unioning closures deduplicates shared same-depth ancestors into single execution
rows before enforcing $|S(U)\setminus S_0|\le B_{\max}$ and
$|S(U)|\le W_{\max}^{(M)}$, retaining all feasible batches in $\mathcal{F}_t$
(Section~\ref{sec:problem}), including $S_0$ ($U=\varnothing$).

\subsection{Critical-Path Benefit Model and Reduction}
\label{subsec:benefit}

\textbf{Critical-path completion model.} For a terminal event $\pi$ ending at
node $e(\pi)$, let $\mathcal{I}_{\pi,t}=\{v\in\pi:s_v<D\}$ contain its
unfinished nodes. Let $r_{\pi,t}(v)\ge1$ be the release offset, in calls, before
$v$'s next execution opportunity if omitted from call $t$. It is 1 along the
preferred chain, becomes $\max(r_{\pi,t}(p(v)),D-s_{p(v)})$ at the first
divergence, and is inherited downstream. \textit{Intuitively, $\max(r_{\pi,t}(p(v)), D - s_{p(v)})$ models the waiting delay of an off-chain branch: its descendants cannot naturally resume until the diverging parent finishes its remaining $D - s_{p(v)}$ rounds of full-depth verification.} Offsets are non-decreasing along paths. Define predicted finish times, the path bottleneck, and its
critical node set as
\begin{equation}
  \begin{aligned}
    \ell_{\pi,t}(v)&=r_{\pi,t}(v)+D-s_v,\\
    L_{\pi,t}&=\max_{v\in\mathcal{I}_{\pi,t}}\ell_{\pi,t}(v),\\
    K_{\pi,t}&=\{v\in\mathcal{I}_{\pi,t}:\ell_{\pi,t}(v)=L_{\pi,t}\}.
  \end{aligned}
  \label{eq:critical}
\end{equation}
Set $L_{\pi,t}=0$ and $K_{\pi,t}=\varnothing$ for a finished path.
Advancing batch $S$ decreases each selected node's finish time by one.
For a nonempty $K_{\pi,t}$, the bottleneck therefore moves earlier by one call
iff $K_{\pi,t}\subseteq S$. With reference call time $t_{\mathrm{ref},t}$
(Section~\ref{subsec:cost}), the benefit over $S_0$ is
\begin{equation}
  \begin{split}
    \widehat{B}_t(S)=t_{\mathrm{ref},t}
    \sum_{\substack{\pi\in\Pi_t\\K_{\pi,t}\ne\varnothing}}\widehat{P}_t(\pi)
    \bigl(&\mathbf{1}[K_{\pi,t}\subseteq S]\\
    &-\mathbf{1}[K_{\pi,t}\subseteq S_0]\bigr).
  \end{split}
  \label{eq:bhat}
\end{equation}

\textbf{Proposition 1 (Critical-set reduction).}
Suppose depths are non-increasing and release offsets are non-decreasing along
root-to-leaf paths. For any terminal event with unfinished nodes and any
dependency-closed feasible batch $S$,
\begin{equation}
  \mathbf{1}[K_{\pi,t}\subseteq S]=\mathbf{1}[e(\pi)\in S].
  \label{eq:reduction}
\end{equation}
Consequently, with terminal mass
$m_t(v)=\sum_{\pi:e(\pi)=v}\widehat{P}_t(\pi)$,
\begin{equation}
  \widehat{B}_t(S)=t_{\mathrm{ref},t}
  \sum_{v\in S\setminus S_0}m_t(v).
  \label{eq:additive-benefit}
\end{equation}
\textbf{Proof.} Depth monotonicity makes $e(\pi)$ unfinished whenever any
ancestor is unfinished. For each unfinished parent--child pair,
$\ell(c)-\ell(p)=(r(c)-r(p))+(s_p-s_c)\ge0$, so $e(\pi)\in K_{\pi,t}$.
Any critical ancestor ties the endpoint only if every intervening depth and
release offset is equal. It therefore belongs to $A_t(e(\pi))$ and must be
selected whenever the endpoint is selected. This proves
Equation~\ref{eq:reduction}; if the endpoint is ineligible, both indicators
are zero. Summing over events yields Equation~\ref{eq:additive-benefit}, since
$S_0\subseteq S$ and finished endpoints are unselectable. $\square$

\textbf{Terminal probability mass.} CASS expands retained, unpaused, non-stop
edges to horizon $H_t=\max(8,|S_0|+1)$, folding stop successors into exit.
Let $a_v$ be arriving probability mass ($a_{\mathrm{root}}=1$), $q_{vc}$ the
conditional weight of enumerable child $c$, and $Q_v=\sum_cq_{vc}$. At internal
nodes strictly within the horizon,
\begin{equation}
  \begin{aligned}
    a_c&=a_v\frac{q_{vc}}{\max(1,Q_v)},\\
    a_{v,\mathrm{exit}}&=a_v\max(0,1-Q_v).
  \end{aligned}
  \label{eq:mass}
\end{equation}
Set $m_t(v)=a_v$ at leaves and horizon boundaries, and
$m_t(v)=a_{v,\mathrm{exit}}$ elsewhere. \textit{In Eq.~(\ref{eq:mass}), any probability mass unassigned to retained children remains at $v$ as exit mass $a_{v,\text{exit}}$, conserving $\sum_v m_t(v)=1$ so shared prefixes are never double-counted.} Confirmed tokens
receive transition weight 1; intermediate edges use calibrated confidences or
latest screening distributions; remaining edges use historical priors with
reserved exit mass (Appendix~\ref{app:calibration}).

\subsection{Hardware-Aware Marginal Cost and Online Realization}
\label{subsec:cost}

\textbf{Role-based marginal cost.} Each recurrent call executes up to three
roles $r\in\{\mathrm{pre},\mathrm{core},\mathrm{coda}\}$: embedding depth-$0$
rows (\textbf{Pre}), advancing all rows through one shared recurrent round
(\textbf{Core}), and projecting rows reaching
$\mathcal{D}_{\mathrm{read}}$ (\textbf{Coda}), with real row counts
$w_{\mathrm{pre}}(S)=|\{v\in S:s_v=0\}|$, $w_{\mathrm{core}}(S)=|S|$, and
$w_{\mathrm{coda}}(S)=|\{v\in S:s_v+1\in\mathcal{D}_{\mathrm{read}}\}|$. Each
role maps its real count to a captured CUDA Graph width (exact integer or upward
bucket rounding) and skips execution when zero. Offline per-role profiling
across widths and context strata produces monotone lookup curves $C_{r,t}(w)$
with $C_{r,t}(0)=0$, yielding the merged-batch
marginal cost
\begin{equation}
  \begin{split}
    \widehat{\Delta C}_{M,t}(S)
    =\sum_{r\in\{\mathrm{pre},\mathrm{core},\mathrm{coda}\}}
    \bigl[&C_{r,t}(w_r(S))\\
    &-C_{r,t}(w_r(S_0))\bigr],
  \end{split}
  \label{eq:rolecost}
\end{equation}
which captures shared bucket headroom and deduplicated ancestors automatically.

\textbf{Reference step time and regularized objective.} A complete token trajectory requires one Pre execution, $D$ recurrent Core executions, and $m$ Coda readouts. We amortize these costs over the $D$ recurrent rounds using the current main-chain width as the reference operating point. Letting $n_t=|S_0|$,
$m=|\mathcal{D}_{\mathrm{read}}|$, and $\overline{C}_{r,t}(n_t)$ be the device
replay time of role $r$ at width $n_t$, the reference call time amortizes Pre
and Coda over depth $D$:
$t_{\mathrm{ref},t}=\overline{C}_{\mathrm{core},t}(n_t)+(\overline{C}_{\mathrm{pre},t}(n_t)+m\,\overline{C}_{\mathrm{coda},t}(n_t))/D$.
Combining Proposition 1 with the non-additive marginal hardware cost and a
per-row penalty $\lambda\ge0$ gives the joint objective
\begin{equation}
  \begin{split}
    G_t(S)={}&t_{\mathrm{ref},t}\sum_{v\in S\setminus S_0}m_t(v)\\
    &-\widehat{\Delta C}_{M,t}(S)-\lambda\,|S\setminus S_0|.
  \end{split}
  \label{eq:score}
\end{equation}
The admission penalty introduces a minimum benefit requirement for speculative execution, discouraging low-value additions and accounting for uncertainty in estimated benefits and marginal costs. It also prevents excessive expansion when additional rows fit within an existing CUDA Graph bucket.
CASS dispatches $\arg\max_{S\in\mathcal{F}_t}G_t(S)$ if the maximum is
positive (breaking ties toward fewer added rows), and $S_0$ otherwise.

\paragraph{Bitmask realization and lossless pruning.}
Dependency closures and role memberships use 64-bit masks, reducing batch unions and role counts over $|U| \le B_{\max}$ to bitwise OR and popcount. For every-round readout models, a provable cost--benefit bound skips enumeration whenever $S_0$ is optimal, preserving exact full-search decisions (Appendix~\ref{app:algo}).

\section{Experiments}
\label{sec:experiments}

\subsection{Experimental Setup}
\label{subsec:exp-setup}

\textbf{Models and hardware.} We evaluate CASS on NVIDIA RTX 4090 and RTX A6000
GPUs across two looped language model families: Ouro-1.4B, Ouro-2.6B, and their
Thinking checkpoints ($D=4$) \citep{ouro2026}, and Huginn-3.5B ($D=32$)
\citep{huginn2025}. Both families retain up to 33 tree nodes and use default
scheduling parameters $B_{\max}=3$ extra rows and $\lambda=40~\mu\text{s/row}$.

\textbf{Benchmarks.} All five checkpoints are evaluated on Main Suite:
2,414 requests from GSM8K (300; \citealp{gsm8k2021}), MATH-500
(300; \citealp{math2021,math5002023}), HumanEval
(164; \citealp{humaneval2021}), MBPP (300; \citealp{mbpp2021}), and
BBH (1,350; \citealp{bbh2023}). Spec-Bench \citep{specbench2024} contains
560 generations. Both panels use a 4,096-token context window and a 256-token
generation cap. Both Thinking checkpoints also run AIME 2024/2025 (60 problems;
17,408-token context, 16,384-token cap). Controlled analyses, counterfactuals,
and ablations (Sections~\ref{subsec:exp-efficiency}--\ref{subsec:exp-ablation})
use a stratified 160-request holdout (32 per Main Suite dataset).

\textbf{Baselines and protocol.} We evaluate recurrent self-speculative decoding methods that operate on the same pretrained checkpoints without additional parameter training. Our comparison includes four concurrent methods satisfying this criterion: WaveFront \citep{wavefront2026}, LoopFill \citep{loopfill2026}, LoopSkim \citep{loopskim2026}, and CopyLoop \citep{copyloop2026}. On RTX A6000, CASS is
evaluated against same-model-GPU full-depth AR. All methods process identical prompt
orders at batch size 1 under greedy decoding with BF16 weights and KV caches
(protocol details: Appendix~\ref{app:calibration}; FP32 exact-equivalence verification and BF16 numerical drift: Appendix~\ref{app:per-dataset}). Tree methods retrieve suffixes from the current context and earlier completed outputs
in the run.

\textbf{Metrics.} Let $N$ be committed post-prefill tokens, $C$ sequential
logical recurrent calls (including non-commit calls; AR counts $D$ calls per
token), and $T$ end-to-end decode wall-clock time (including host scheduling and
device execution). We report \textbf{tokens per recurrent call} ($N/C$),
\textbf{throughput} ($N/T$, token/s), speedup over same-model-GPU AR, and normalized
\textbf{Work} / \textbf{Graph Work} (real or CUDA-Graph-padded Core rows divided
by $D\cdot N$).

\subsection{End-to-End Decoding Performance}
\label{subsec:exp-e2e}

\textbf{Main Suite and Spec-Bench (Table~\ref{tab:main}).} On RTX 4090, CASS
achieves the highest throughput across \textbf{all 10/10 model--panel
combinations} (Table~\ref{tab:main}), delivering
\textbf{$2.64\times$--$6.48\times$} speedup over full-depth AR,
\textbf{$+$4.8\%--$+$18.1\%} over each panel's fastest competing baseline, and
\textbf{$+$12.3\%--$+$45.2\%} over LoopFill, while leading on \textbf{29/30}
individual model--dataset pairs (Appendix Table~\ref{tab:perdataset}). Notably, CASS
simultaneously attains the highest $N/C$ across all 10 panels (e.g., 1.731
vs.\ 1.525 for LoopFill on Ouro-2.6B Main Suite; Appendix Table~\ref{tab:nc}), and its
advantage widens on deep-recurrence Huginn (\textbf{$+$17.5\%} over
LoopSkim and \textbf{$+$45.2\%} over LoopFill on Main Suite), where wasted
multi-round branches and batch-width overheads are most costly.

\begin{table*}[t]
  \centering
  \scriptsize
  \setlength{\tabcolsep}{1.5pt}
  \begin{tabular}{llcccccc}
    \toprule
    \textbf{Model} & \textbf{Panel} & \textbf{AR} & \textbf{WaveFront} &
    \textbf{LoopFill} & \textbf{LoopSkim} & \textbf{CopyLoop} &
    \textbf{CASS (Ours)} \\
    \midrule
Ouro-1.4B & Main Suite & 75.93 (1.00$\times$) & 173.54 (2.29$\times$) & 255.60 (3.37$\times$) & 267.52 (3.52$\times$) & 229.62$^\dagger$ (3.02$\times$) & \textbf{300.08 (3.95$\times$)} \\
    Ouro-1.4B & Spec-Bench & 74.66 (1.00$\times$) & 154.28 (2.07$\times$) & 218.86 (2.93$\times$) & 238.95 (3.20$\times$) & 193.10$^\dagger$ (2.59$\times$) & \textbf{250.47 (3.35$\times$)} \\
    Ouro-1.4B-Thinking & Main Suite & 75.83 (1.00$\times$) & 151.89 (2.00$\times$) & 212.02 (2.80$\times$) & 206.06 (2.72$\times$) & 171.12$^\dagger$ (2.26$\times$) & \textbf{248.26 (3.27$\times$)} \\
    Ouro-1.4B-Thinking & Spec-Bench & 74.59 (1.00$\times$) & 127.31 (1.71$\times$) & 169.31 (2.27$\times$) & 171.60 (2.30$\times$) & 136.04$^\dagger$ (1.82$\times$) & \textbf{196.94 (2.64$\times$)} \\
    Ouro-2.6B & Main Suite & 38.60 (1.00$\times$) & 101.55 (2.63$\times$) & 161.74 (4.19$\times$) & 157.33 (4.08$\times$) & 146.39$^\dagger$ (3.79$\times$) & \textbf{190.96 (4.95$\times$)} \\
    Ouro-2.6B & Spec-Bench & 38.09 (1.00$\times$) & 94.76 (2.49$\times$) & 150.96 (3.96$\times$) & 164.85 (4.33$\times$) & 144.05$^\dagger$ (3.78$\times$) & \textbf{175.27 (4.60$\times$)} \\
    Ouro-2.6B-Thinking & Main Suite & 38.47 (1.00$\times$) & 89.98 (2.34$\times$) & 136.60 (3.55$\times$) & 119.66 (3.11$\times$) & 104.95$^\dagger$ (2.73$\times$) & \textbf{158.02 (4.11$\times$)} \\
    Ouro-2.6B-Thinking & Spec-Bench & 37.90 (1.00$\times$) & 75.34 (1.99$\times$) & 109.53 (2.89$\times$) & 100.70 (2.66$\times$) & 84.15$^\dagger$ (2.22$\times$) & \textbf{122.98 (3.24$\times$)} \\
    Huginn-3.5B & Main Suite & 8.31 (1.00$\times$) & 22.25 (2.68$\times$) & 37.09 (4.46$\times$) & 45.85 (5.52$\times$) & 37.33 (4.49$\times$) & \textbf{53.87 (6.48$\times$)} \\
    Huginn-3.5B & Spec-Bench & 8.29 (1.00$\times$) & 19.44 (2.34$\times$) & 31.41 (3.79$\times$) & 38.58 (4.65$\times$) & 31.12 (3.75$\times$) & \textbf{44.00 (5.31$\times$)} \\
    \bottomrule
  \end{tabular}
  \caption{End-to-end RTX 4090 decoding throughput (token/s) and speedup over
  full-depth AR on Main Suite and Spec-Bench. Bold marks highest throughput per
  row; $^\dagger$ denotes CopyLoop's original backend.}
  \label{tab:main}
\end{table*}

\textbf{Cross-GPU and per-dataset performance.} Using device-specific role-cost profiles with the same scheduling objective, CASS achieves $2.95\times$--$9.23\times$ per-dataset speedups over full-depth AR on RTX A6000, reaching $7.15\times$ (40.24 tokens/s) on Huginn-3.5B across the Main Suite. Code generation exhibits particularly large gains, with HumanEval reaching $8.33\times$ and $9.23\times$ on RTX 4090 and RTX A6000, respectively. Appendix Figure~\ref{fig:perdataset} and Tables~\ref{tab:perdataset}--\ref{tab:a6000} provide the complete breakdown.

\textbf{Long-horizon reasoning on AIME.} We evaluate long-horizon decoding on AIME 2024/2025 using the Ouro Thinking checkpoints with a generation cap of 16,384 tokens. Under extended greedy generation, these checkpoints exhibit sustained periodic repetition on a subset of problems. Repeated token patterns create highly predictable continuations and retrieval opportunities that can disproportionately affect speculative decoding throughput.

We therefore evaluate both methods on a common non-repetitive subset, excluding a problem whenever either method exhibits sustained repetition. This yields 33 and 38 problems for Ouro-1.4B-Thinking and Ouro-2.6B-Thinking, respectively. CASS achieves 150.34 and 117.03 tokens/s, corresponding to $-1.77\%$ and $+5.92\%$ relative to LoopSkim (Table~\ref{tab:aime}).

\subsection{Computational Efficiency and Single-Step Counterfactual Analysis}
\label{subsec:exp-efficiency}

\begin{figure}[t]
  \centering
  \includegraphics[width=\columnwidth]{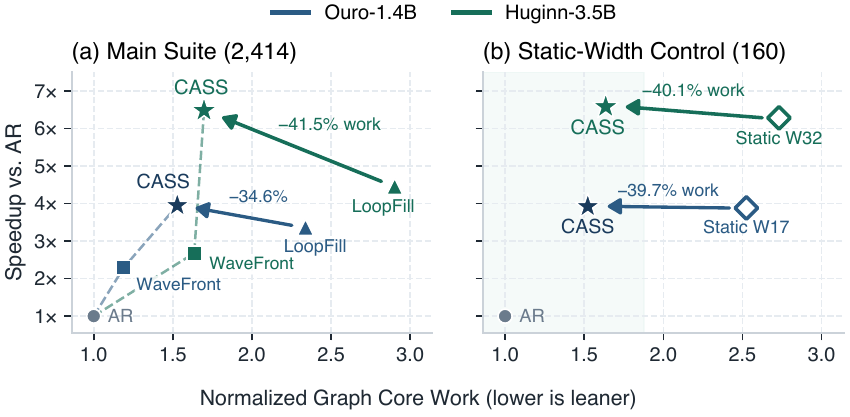}
  \caption{Work--speedup Pareto frontier on RTX 4090. (a)~Main Suite comparing
  AR, WaveFront, LoopFill, and CASS. (b)~Static-width control on the holdout
  panel comparing Static W17/W32 against CASS, using three-run rotated means.
  Dashed lines mark Pareto frontiers. Speedups are over AR.}
  \label{fig:pareto}
\end{figure}

\textbf{Work--speedup Pareto frontier (Figure~\ref{fig:pareto}).} Across all 30
Main Suite and Spec-Bench model--dataset pairs on RTX 4090, CASS speeds up
LoopFill by \textbf{12.3\%--52.4\%} while simultaneously cutting Graph Work by
\textbf{29.4\%--45.3\%}. As shown in Figure~\ref{fig:pareto}, both Ouro-1.4B and
Huginn advance onto the upper-left Pareto frontier over AR, WaveFront, and
LoopFill on Main Suite (Figure~\ref{fig:pareto}(a)), and cut Graph Work by
\textbf{39.7\%--40.1\%} relative to static
max-width controls on the holdout panel, with throughput gains of $+1.04\%$ to $+4.73\%$ across the two GPUs (Figure~\ref{fig:pareto}(b)).

\textbf{Call count vs.\ step latency decomposition.} Writing per-token latency as
$T/N=(C/N)(T/C)$ highlights both levers of acceleration. On Huginn Spec-Bench,
CASS reduces sequential calls per token from \textbf{5.96} (LoopFill) to
\textbf{4.25} at nearly identical step latency (5.340 vs.\ 5.344~ms), lifting
throughput from 31.41 to 44.00 token/s. Conversely, on the 56 exact-match Huginn
requests (Figure~\ref{fig:teaser}(c)), CASS slightly raises calls per token from
2.83 (Static W32) to 2.87 while shrinking mean step latency from 5.855 to
5.662~ms, yielding a net \textbf{$+$1.80\%} throughput gain (95\% paired CI
$[0.36\%, 3.20\%]$).

\textbf{Single-step counterfactual analysis.} To isolate the average latency
effect of individual scheduling decisions, we replay each holdout request step by
step: holding the exact pre-decision tree state fixed, we replace CASS's chosen
batch with the main chain $S_0$ for a single step and immediately resume the same
policy thereafter. On exact-output single-step intervention pairs (RTX 4090), the
additional rows selected by CASS reduce mean cumulative CUDA Graph time relative
to executing only $S_0$ at that step by \textbf{$+$0.417~ms} (95\%
request-clustered CI $[+$0.296, $+$0.545], 12,227 pairs) on Ouro-1.4B and
\textbf{$+$4.341~ms} ($[+$1.435, $+$7.315], 65,835 pairs) on Huginn-3.5B
(Appendix Table~\ref{tab:counterfactual}).

\subsection{Ablation Study and Hyperparameter Sensitivity}
\label{subsec:exp-ablation}

\begin{table}[t]
  \centering
  \scriptsize
  \setlength{\tabcolsep}{3pt}
  \begin{tabular}{lccc}
    \toprule
    \textbf{Setting} & \textbf{Cost-Only} & \textbf{Prob-Only} &
    \shortstack{\textbf{CASS}\\(\textbf{Full Joint})} \\
    \midrule
    Ouro-4090 & 281.92 / 1.809 & 288.93 / 1.761 & \textbf{297.92 / 1.522} \\
    Huginn-4090 & 51.19 / 1.559 & 53.77 / 1.536 & \textbf{54.69 / 1.479} \\
    Ouro-A6000 & 205.96 / 1.820 & 213.26 / 1.786 & \textbf{220.70 / 1.529} \\
    Huginn-A6000 & 37.64 / 1.585 & 38.96 / 1.563 & \textbf{39.83 / 1.520} \\
    \bottomrule
  \end{tabular}
  \caption{In-framework execution allocation comparison on the 160-request holdout panel. Cells report three-run rotated mean throughput (token/s) / normalized real Core Work. Bold marks the highest throughput and lowest Work in each setting.}
  \label{tab:allocation}
\end{table}

Cost-Only and Prob-Only first maximize the number of feasible extra rows. They then minimize marginal role cost plus the admission penalty, or maximize summed node reachability, respectively.

\textbf{Joint allocation (Table~\ref{tab:allocation}).} Across four model--GPU settings and all 12/12 rotated runs, CASS achieves the highest throughput and lowest real Core Work. Against Cost-Only, it improves throughput by 5.7\%--7.2\% while saving 4.1\%--16.0\% real Core Work. Against Prob-Only, it improves throughput by 1.7\%--3.5\% while cutting real Core Work by 13.6\%--14.4\% on Ouro and 2.8\%--3.7\% on Huginn (plus 6.32\% Graph Work on Huginn RTX 4090). Against brute-force Static W17/W32 (Appendix Table~\ref{tab:staticwidth}), CASS reduces real Core Work by 37.9\%--40.9\% while improving throughput in all four settings: +1.04\% (Ouro) and +4.73\% (Huginn) on RTX 4090, and +3.99\% and +1.32\% on RTX A6000.

\textbf{Candidate management.} Deferring shallow suffix retrieval until after re-rooting and restricting queries to the next executable main chain (at the same cap of 8 queries/step) eliminates 42.4\% of shallow lookups ($127{,}137 \to 73{,}238$) and lifts Ouro-1.4B throughput from 267.13 to 275.84 token/s (+3.26\%). On Huginn-3.5B (Main Suite, W32), D16 supplementation raises $N/C$ from 0.258 to 0.269 and throughput from 48.71 to 50.50 token/s (+3.66\%; Appendix Table~\ref{tab:candmgt}).

\textbf{Scoring, joint selection, and role costs (Appendix Table~\ref{tab:scoring}).} On Huginn-3.5B, replacing terminal mass with node reachability changes 65.68\% of allocation decisions. Terminal-mass scoring improves throughput by 1.30\% and reduces padded Core work by 3.11\% relative to this variant. Joint enumeration and role-aware cost modeling provide further evidence that accounting for shared dependencies and execution-width costs improves allocation efficiency. The complete objective achieves the highest throughput and lowest real and padded Core work among all evaluated variants.

Huginn provides a particularly useful setting for examining these design choices because its sparse readouts and discrete execution widths create substantial variation in candidate dependencies and marginal costs.

\begin{figure}[t]
  \centering
  \includegraphics[width=\columnwidth]{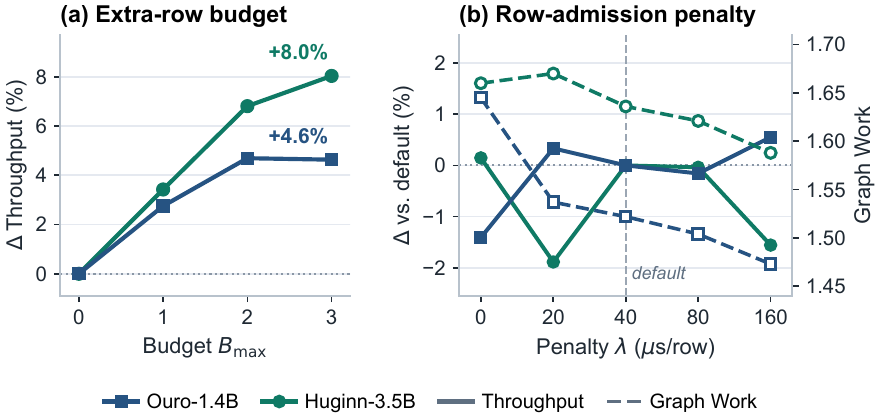}
  \caption{Hyperparameter sensitivity on the holdout panel (RTX 4090).
  (a)~Throughput gain over main-chain-only execution ($B_{\max}=0$) as extra-row
  budget increases to 3. (b)~Throughput stability relative to default
  $\lambda=40~\mu\text{s/row}$ (left axis) alongside monotone Graph Work
  reduction (right axis).}
  \label{fig:sensitivity}
\end{figure}

\textbf{Budget $B_{\max}$ and penalty $\lambda$ sensitivity (Figure~\ref{fig:sensitivity}).} Scaling $B_{\max}$ from 0 to 3 increases throughput over main-chain-only execution by +4.6\% on Ouro-1.4B (saturating near 2--3) and +8.0\% on Huginn (gaining $\sim$1.2\% from 2 to 3; Figure~\ref{fig:sensitivity}(a)). Sweeping $\lambda \in [0, 160]\,\mu\text{s/row}$ (Figure~\ref{fig:sensitivity}(b)) keeps throughput within $\pm 2\%$ of default while monotonically reducing Graph Work from 1.645 to 1.473 (Ouro) and 1.660 to 1.588 (Huginn), placing $\lambda = 40\,\mu\text{s/row}$ at a favorable speed--compute knee.

\section{Conclusion}
\label{sec:conclusion}

CASS combines reversible candidate management with dependency-closed speculative batching. Under causal closure, its one-step critical-path surrogate equals terminal probability mass, with batch costs estimated from Pre, Core, and Coda profiles. Across five checkpoints, CASS leads all 10 RTX 4090 Main Suite and Spec-Bench panels by 4.8\%--18.1\% over the fastest baseline (up to $6.48\times$ AR). It cuts Graph Work by 32.8\%--45.3\% versus LoopFill and exceeds static wide-batch throughput in all four holdout settings with 37.9\%--40.9\% less real Core Work. On RTX A6000 Main Suite, it reaches $7.15\times$ overall speedup over AR.

\section*{Limitations}

Our evaluation focuses on single-request greedy decoding and relies on a
one-step lookahead surrogate paired with offline role-cost profiling and readout
calibration. Extending critical-path marginal allocation to sampling-based
generation and multi-request continuous batching, where speculative rows across
concurrent requests compete for shared GPU width buckets, as well as
incorporating lightweight online calibration or multi-step value estimation are
promising directions for future work.

\bibliography{custom}

\clearpage
\appendix

\renewcommand{\dbltopfraction}{0.95}
\renewcommand{\dblfloatpagefraction}{0.6}
\renewcommand{\topfraction}{0.9}
\renewcommand{\textfraction}{0.05}
\setcounter{dbltopnumber}{4}
\makeatletter
\setlength{\@fptop}{0pt}
\setlength{\@dblfptop}{0pt}
\makeatother

\renewcommand{\thetable}{\thesection\arabic{table}}
\renewcommand{\thefigure}{\thesection\arabic{figure}}
\renewcommand{\theHtable}{\thesection.\arabic{table}}
\renewcommand{\theHfigure}{\thesection.\arabic{figure}}
\setcounter{table}{0}
\setcounter{figure}{0}

\twocolumn[{
\begin{minipage}{\textwidth}
\captionsetup{hypcap=false}
\noindent\begin{minipage}{\dimexpr(\textwidth-\columnsep)/2\relax}
\section{Algorithm Details, Model Instantiations, and Calibration}
\label{app:details}
\setcounter{table}{0}
\setcounter{figure}{0}

\subsection{Online Algorithm, State Representation, and Engineering Details}
\label{app:algo}

\end{minipage}
\par\medskip
\begin{algorithm}[H]
  \small
  \caption{Critical-path-aware online scheduling}
  \label{alg:online}
  \begin{algorithmic}[1]
    \REQUIRE target depth $D$, readout set $\mathcal{D}_{\mathrm{read}}$,
             extra budget $B_{\max}$, width cap $W_{\max}^{(M)}$, role cost
             curves $C_r$, admission penalty $\lambda$.
    \STATE Prefill prompt to obtain the first committed token; initialize root
           and suffix retriever.
    \STATE If decoding continues, run initial root retrieval and prune tree to
           retained capacity.
    \WHILE{generation has not terminated}
      \item[]\textbf{Prepare candidates}
      \STATE Construct baseline main-chain batch $S_0$ via preferences and causal
             readiness.
      \STATE Propagate dependency closures $A_t(v)$ in position order to form
             eligible set $\mathcal{U}_t$.
      \STATE Expand tree to horizon $H_t$; compute terminal masses $m_t(v)$.
      \item[]\textbf{Select and execute}
      \STATE Enumerate feasible $S(U)$ with $|U|\le B_{\max}$; score $G_t(S)$ via
             terminal masses $m_t(v)$ and role cost curves $C_r$.
      \STATE If $\max_{S}G_t(S)>0$ then $S^\star\leftarrow\arg\max_S G_t(S)$ else
             $S^\star\leftarrow S_0$.
      \STATE Execute non-empty Pre, Core, and Coda CUDA Graphs for $S^\star$;
             collect readouts.
      \item[]\textbf{Apply feedback and reuse states}
      \STATE If root reaches full depth $D$, trace confirmable prefix and suppress
             incompatible subtree updates.
      \STATE Update node depths and readout feedback (reversible pause/resume),
             prune, and register pending retrievals.
      \STATE Commit full-depth confirmed prefix continuously, reuse winning
             subtree states, and re-root.
      \STATE If decoding continues, run deferred root lookup (if needed) and
             fulfill pending retrievals along next main chain.
      \STATE Prune if retrieval inserts new nodes; synchronize executor state
             slots and KV caches to retained tree nodes.
    \ENDWHILE
  \end{algorithmic}
\end{algorithm}
\end{minipage}
}]

\begin{table*}[!tbp]
  \centering
  \footnotesize
  \setlength{\tabcolsep}{4pt}
  \begin{tabular}{p{4.4cm} p{5.3cm} p{5.3cm}}
    \toprule
    \textbf{Configuration} & \textbf{Ouro (1.4B / 2.6B \& Thinking)} & \textbf{Huginn-3.5B} \\
    \midrule
        Target recurrent depth $D$ & 4 & 32 \\
    Readout depths $\mathcal D_{\mathrm{read}}$ & R1, R2, R3, R4 & D4, D8, D16, D24, D32 \\
    Initial proposal checkpoints (top-2) & R1, R2 & D4, D8 \\
    Mid-depth supplementation & None (R3 screens \& resumes only) & D16 inserts missing non-stop primary \\
    Final verification \& commit & R4 argmax & D32 argmax \\
    \addlinespace[3pt]
    Retained tree capacity (incl. root) & 33 & 33 \\
    Real Core width limit $W_{\max}^{(M)}$ & 17 & 32 \\
    Extra-row budget $B_{\max}$ & 3 & 3 \\
    Admission penalty $\lambda$ & 40 $\mu$s / extra row & 40 $\mu$s / extra row \\
    \addlinespace[3pt]
    CUDA Graph capture widths & Exact integers 1--17 & Discrete buckets {1, 2, 4, 8, 12, 16, 24, 32} \\
    Profiled context strata (tokens) & Short: 128, 512, 1,024, 2,048;\newline Long: 128, 512, 2,048, 4,096, 8,192, 12,288, 16,384 & 128, 256, 1,024 \\
    Shallow suffix retrieval cap & 8 queries / call & 8 queries / call \\
    \bottomrule
  \end{tabular}
  \caption{Summary of CASS instantiation parameters for Ouro and Huginn.}
  \label{tab:instantiation}
\end{table*}

\textbf{Node state representation.} For each retained node $v\in\mathcal{V}_t$ in
the candidate tree $\mathcal{T}_t=(\mathcal{V}_t,\mathcal{E}_t)$, the scheduler
maintains the state tuple
\begin{equation}
  \operatorname{State}_t(v)
  =\bigl(x_v,\,p(v),\,i_v,\,s_v,\,\mathbf{h}_v,\,\mathcal{K}_v,\,\xi_v\bigr),
  \label{eq:state-appx}
\end{equation}
Here $x_v$, $p(v)$, $i_v$, and $s_v\in\{0,\ldots,D\}$ denote the token,
logical parent, position, and completed rounds. The hidden state $\mathbf h_v$
and per-depth KV cache $\mathcal K_v$ store computed values; $\xi_v$ stores
latest readout feedback, the verified successor, pause flag, and pending retrieval
triggers. Re-rooting changes $p(v)$ but preserves physical ancestry indices
$\operatorname{Anc}_t(v)$ for committed-prefix KV access.

\textbf{Re-admission and pruning tie-breaking.} Deeper screening restores a
previously zero-weighted edge's retention weight upon re-admission and unpauses its subtree
(Section~\ref{subsec:candidate}). Capacity pruning ranks non-root nodes by the
root-to-node product of weights in $[0,1]$, breaking ties by earlier position
$i_v$ and then node ID.

\textbf{Trigger and root-lookup coalescing.} Pending shallow triggers on the
same anchor are coalesced. Retrieval runs at the initial root; after a
multi-token commit, root lookup is deferred and coalesced onto the first
post-commit root requiring computation (Section~\ref{subsec:candidate}).

\textbf{Intra-step suppression and root promotion.} A full-depth root readout
first traces the confirmable prefix, suppressing incompatible subtrees'
intermediate expansions and screening updates in that call. A promoted child
unpauses itself and refreshes outgoing-edge eligibility from its latest stored
feedback (Section~\ref{subsec:candidate}).

\textbf{Main-chain fallback order.} For unfinished nodes without readout
feedback, successor selection breaks ties by edge weight, completed depth
$s_v$, then creation order (Section~\ref{subsec:closure}).

\textbf{Formal physical dependency closure and lossless upper-bound pruning.}
Let $\mathcal{R}_t(v)\subseteq\operatorname{Anc}_t(v)$ denote the subset of
$v$'s physical causal ancestors lacking cached round-$(s_v+1)$ KV states.
Whenever $v$ is eligible and every ancestor in $\mathcal{R}_t(v)$ resides at the
same depth $s_v$ and is legally runnable in the current call, its dependency
closure is $A_t(v)=\{v\}\cup\mathcal{R}_t(v)$, which depth monotonicity
($s_{p(u)}\ge s_u$) computes in a single sequence-order pass
(Section~\ref{subsec:closure}). Our C++/Python bitmask selector also
supports general critical-set mask checks, which give the same batch scores as
Proposition 1 on every dependency-closed feasible batch.

For architectures performing a readout at every recurrent round (such as Ouro),
every added row necessarily increments both Core and Coda widths. When
$|S_0|=W_{\max}^{(M)}$, no addition is feasible and $S_0$ is dispatched
immediately. Otherwise, by monotonicity of $C_{r,t}$, the single-row Core and
Coda increments
$[C_{\mathrm{core},t}(w_{\mathrm{core}}(S_0)+1)-C_{\mathrm{core},t}(w_{\mathrm{core}}(S_0))]
+[C_{\mathrm{coda},t}(w_{\mathrm{coda}}(S_0)+1)-C_{\mathrm{coda},t}(w_{\mathrm{coda}}(S_0))]
+\lambda$ form a lower bound on any addition's cost and penalty.
Meanwhile, whenever $S_0$ forms a contiguous root-anchored chain, summing the
transition weights $q_{vc}$ of unpaused, non-stop off-main-chain outgoing edges along $S_0$ and
multiplying by $t_{\mathrm{ref},t}$ upper-bounds $\widehat{B}_t(S)$ over
all feasible batches. Whenever this upper bound does not exceed the cost lower
bound, bypassing combination enumeration and directly dispatching $S_0$ is 100\%
mathematically equivalent to full search.

\subsection{Model Instantiations, Calibration, and Hardware Measurement}
\label{app:calibration}

Table~\ref{tab:instantiation} summarizes Ouro ($D=4$, exact widths,
R1/R2 proposals, R3 screening and resumption) and Huginn ($D=32$, bucketed
widths, D4/D8 proposals, D16 missing-primary supplementation, D24 screening).

\textbf{Readout probability calibration.} When a node has completed full-depth
verification, edge weight $1$ is assigned to the confirmed token. For Ouro, R1
and R2 top-2 readouts are binned by the confidence ratio $p_2/p_1$ (cutoffs
0.15, 0.40, 0.70) and mapped to empirical final-commit hit rates calibrated on
trajectories strictly disjoint from all evaluation benchmarks; R3 assigns a
confidence-binned calibrated backup win rate while capping the primary weight at
$1-q_{\mathrm{alt}}$; nodes without readouts map historical edge weights
(cutoffs 0.10, 0.30, 0.55) to empirical hit frequencies. For Huginn, intermediate
edges use the latest screening or shallow readout distribution; nodes without
readouts distribute a total prior mass of 0.75 proportionally across active
historical weights (or to the preferred child if weights sum to zero), reserving
0.25 for exit mass.

\textbf{Model-specific probability estimation.} Ouro has four recurrent rounds
with a readout at every round. Its existing R1/R2 hit-rate tables and R3 backup
estimates cover the intermediate stages and provide empirical forecasts of
final-verification outcomes. Huginn runs for 32 recurrent rounds with
sparse readouts. Calibration would require verification samples across
checkpoints and branch states. CASS uses the latest readout distribution
for transition weights and the prior above when no readout is available.
Both models use the same terminal-mass construction.

\textbf{Hardware role calibration and measurement protocol.} Pre, Core, and Coda
roles are profiled separately on synthetic chains at each context stratum and
captured width, taking per-cell medians followed by a cumulative maximum over
width to enforce monotonicity. Ouro profiles 1 warmup and 4 measured chains per
(stratum, width) cell, including host Pre batch staging in the Pre curve and
vocabulary reduction / compact readback stream time in the Coda curve, indexing
strata by committed prefix length. Huginn profiles 1 warmup and 7 measured sweeps
across its 8 CUDA Graph buckets using device graph-replay events, indexing strata
by prompt length.

\textbf{Runtime alignment.} Spec-Bench's 560 generations include 80
multi-turn follow-ups conditioned on frozen full-depth AR first-turn responses.
Suffix-retrieving methods use the same retrieval protocol, each accumulating
its own committed outputs. All arms on Ouro-2.6B-Thinking AIME (RTX 4090) use
FP8 E4M3 KV caches for the 17,408-token window. RTX A6000 speedups use dedicated
same-model-GPU AR runs.

\FloatBarrier
\clearpage
\twocolumn[{
\begin{minipage}{\textwidth}
\captionsetup{hypcap=false}
\noindent\begin{minipage}{\dimexpr(\textwidth-\columnsep)/2\relax}
\section{Complete Per-Dataset Evaluation Results and AIME Diagnostics}
\label{app:per-dataset}
\setcounter{table}{0}
\setcounter{figure}{0}

\end{minipage}
\par\medskip
\begin{minipage}{\textwidth}
  \centering
  \footnotesize
  \setlength{\tabcolsep}{3pt}
  \begin{tabular*}{\textwidth}{@{\extracolsep{\fill}}lrlrrrrrr@{}}
    \toprule
    \makebox[70pt][l]{\textbf{Dataset}} & \makebox[24pt][r]{\textbf{Gen.}} & \makebox[36pt][l]{\textbf{Metric}} & \makebox[44pt][r]{\textbf{AR}} & \makebox[44pt][r]{\textbf{WaveFront}} & \makebox[44pt][r]{\textbf{LoopFill}} & \makebox[44pt][r]{\textbf{LoopSkim}} & \makebox[44pt][r]{\textbf{CopyLoop}} & \makebox[44pt][r]{\textbf{CASS}} \\
    \midrule
    \multicolumn{9}{@{}l}{\textbf{Ouro-1.4B}} \\
    \addlinespace[2pt]
    GSM8K & 300 & tok/s & 76.18 & 192.94 & 274.76 & 279.90 & 264.31$^\dagger$ & \textbf{311.98} \\
     &  & Hit & --- & 92.38\% & 98.95\% & 98.69\% & 92.10\% & 99.58\% \\
     &  & Speedup & 1.00$\times$ & 2.53$\times$ & 3.61$\times$ & 3.67$\times$ & 3.47$\times$ & 4.10$\times$ \\
    \addlinespace[2pt]
    MATH-500 & 300 & tok/s & 76.04 & 165.12 & 216.12 & 215.74 & 186.93$^\dagger$ & \textbf{248.65} \\
     &  & Hit & --- & 85.13\% & 97.77\% & 97.59\% & 84.91\% & 98.83\% \\
     &  & Speedup & 1.00$\times$ & 2.17$\times$ & 2.84$\times$ & 2.84$\times$ & 2.46$\times$ & 3.27$\times$ \\
    \addlinespace[2pt]
    HumanEval & 164 & tok/s & 75.77 & 196.31 & 315.69 & \textbf{384.69} & 339.73$^\dagger$ & 374.22 \\
     &  & Hit & --- & 93.61\% & 98.75\% & 98.87\% & 93.32\% & 99.55\% \\
     &  & Speedup & 1.00$\times$ & 2.59$\times$ & 4.17$\times$ & 5.08$\times$ & 4.48$\times$ & 4.94$\times$ \\
    \addlinespace[2pt]
    MBPP & 300 & tok/s & 75.73 & 163.44 & 224.17 & 208.68 & 178.27$^\dagger$ & \textbf{262.62} \\
     &  & Hit & --- & 85.02\% & 97.84\% & 97.34\% & 84.57\% & 98.99\% \\
     &  & Speedup & 1.00$\times$ & 2.16$\times$ & 2.96$\times$ & 2.76$\times$ & 2.35$\times$ & 3.47$\times$ \\
    \addlinespace[2pt]
    BBH & 1,350 & tok/s & 75.91 & 172.09 & 270.04 & 298.63 & 248.73$^\dagger$ & \textbf{322.06} \\
     &  & Hit & --- & 87.54\% & 98.31\% & 98.05\% & 86.95\% & 99.12\% \\
     &  & Speedup & 1.00$\times$ & 2.27$\times$ & 3.56$\times$ & 3.93$\times$ & 3.28$\times$ & 4.24$\times$ \\
    \addlinespace[2pt]
    Spec-Bench & 560 & tok/s & 74.66 & 154.28 & 218.86 & 238.95 & 193.10$^\dagger$ & \textbf{250.47} \\
     &  & Hit & --- & 83.55\% & 97.27\% & 97.29\% & 82.89\% & 98.17\% \\
     &  & Speedup & 1.00$\times$ & 2.07$\times$ & 2.93$\times$ & 3.20$\times$ & 2.59$\times$ & 3.35$\times$ \\
    \midrule
    \multicolumn{9}{@{}l}{\textbf{Ouro-1.4B-Thinking}} \\
    \addlinespace[2pt]
    GSM8K & 300 & tok/s & 76.14 & 165.31 & 225.07 & 221.06 & 190.53$^\dagger$ & \textbf{262.73} \\
     &  & Hit & --- & 85.19\% & 97.89\% & 97.67\% & 84.88\% & 99.03\% \\
     &  & Speedup & 1.00$\times$ & 2.17$\times$ & 2.96$\times$ & 2.90$\times$ & 2.50$\times$ & 3.45$\times$ \\
    \addlinespace[2pt]
    MATH-500 & 300 & tok/s & 76.04 & 165.17 & 214.85 & 214.40 & 185.29$^\dagger$ & \textbf{249.54} \\
     &  & Hit & --- & 85.32\% & 98.00\% & 97.83\% & 85.14\% & 99.06\% \\
     &  & Speedup & 1.00$\times$ & 2.17$\times$ & 2.83$\times$ & 2.82$\times$ & 2.44$\times$ & 3.28$\times$ \\
    \addlinespace[2pt]
    HumanEval & 164 & tok/s & 75.98 & 187.97 & 261.87 & 293.74 & 260.87$^\dagger$ & \textbf{314.58} \\
     &  & Hit & --- & 91.63\% & 97.72\% & 97.88\% & 91.61\% & 98.97\% \\
     &  & Speedup & 1.00$\times$ & 2.47$\times$ & 3.45$\times$ & 3.87$\times$ & 3.43$\times$ & 4.14$\times$ \\
    \addlinespace[2pt]
    MBPP & 300 & tok/s & 75.75 & 169.37 & 240.24 & 254.18 & 212.54$^\dagger$ & \textbf{285.92} \\
     &  & Hit & --- & 87.01\% & 97.26\% & 97.31\% & 86.79\% & 98.70\% \\
     &  & Speedup & 1.00$\times$ & 2.24$\times$ & 3.17$\times$ & 3.36$\times$ & 2.81$\times$ & 3.77$\times$ \\
    \addlinespace[2pt]
    BBH & 1,350 & tok/s & 75.72 & 142.50 & 202.17 & 191.42 & 156.25$^\dagger$ & \textbf{236.38} \\
     &  & Hit & --- & 77.65\% & 95.97\% & 96.02\% & 77.51\% & 97.37\% \\
     &  & Speedup & 1.00$\times$ & 1.88$\times$ & 2.67$\times$ & 2.53$\times$ & 2.06$\times$ & 3.12$\times$ \\
    \addlinespace[2pt]
    Spec-Bench & 560 & tok/s & 74.59 & 127.31 & 169.31 & 171.60 & 136.04$^\dagger$ & \textbf{196.94} \\
     &  & Hit & --- & 72.55\% & 94.01\% & 95.13\% & 72.29\% & 95.70\% \\
     &  & Speedup & 1.00$\times$ & 1.71$\times$ & 2.27$\times$ & 2.30$\times$ & 1.82$\times$ & 2.64$\times$ \\
    \bottomrule
  \end{tabular*}
  \captionof{table}{Per-dataset decoding results on RTX 4090 for Main Suite and Spec-Bench (part 1 of 3). Each dataset has rows for throughput (tok/s), final-verification candidate hit rate (Hit), and speedup over full-depth AR. Gen. is the number of generations; the same count applies to all methods. Bold marks the highest throughput per dataset; $^\dagger$ denotes CopyLoop's original backend on Ouro.}
  \label{tab:perdataset}
\end{minipage}
\end{minipage}
}]
\textbf{Metric definitions and runtime accounting.} Final-verification hit rate is the fraction of committed tokens served by
existing candidates: tree nodes for tree methods, verified drafts for WaveFront, retained
candidates for LoopSkim, and verified chains or continuation heads for CopyLoop.
CopyLoop's $^\dagger$ entries use its original Ouro backend and Table~\ref{tab:main}'s
AR denominator.

\newpage

Each internal recurrent step counts as one logical call, even
when fused into one launch. On Huginn full benchmarks, in-graph KV ancestry
mapping adds $+$0.59\% (Main Suite) and $+$0.49\% (Spec-Bench) throughput under
a fixed schedule, preserving per-request outputs and decisions. This is below
0.6\%, compared with CASS's $+$17.5\%--$+$45.2\% gains over baselines.

\clearpage
\begin{table*}[p]
\begin{minipage}{\textwidth}
\captionsetup{hypcap=false}
\begin{minipage}{\textwidth}
  \centering
  \footnotesize
  \setlength{\tabcolsep}{3pt}
  \begin{tabular*}{\textwidth}{@{\extracolsep{\fill}}lrlrrrrrr@{}}
    \toprule
    \makebox[70pt][l]{\textbf{Dataset}} & \makebox[24pt][r]{\textbf{Gen.}} & \makebox[36pt][l]{\textbf{Metric}} & \makebox[44pt][r]{\textbf{AR}} & \makebox[44pt][r]{\textbf{WaveFront}} & \makebox[44pt][r]{\textbf{LoopFill}} & \makebox[44pt][r]{\textbf{LoopSkim}} & \makebox[44pt][r]{\textbf{CopyLoop}} & \makebox[44pt][r]{\textbf{CASS}} \\
    \midrule
    \multicolumn{9}{@{}l}{\textbf{Ouro-2.6B}} \\
    \addlinespace[2pt]
    GSM8K & 300 & tok/s & 38.75 & 107.03 & 166.16 & 161.52 & 158.01$^\dagger$ & \textbf{187.28} \\
     &  & Hit & --- & 94.09\% & 99.25\% & 99.10\% & 93.91\% & 99.79\% \\
     &  & Speedup & 1.00$\times$ & 2.76$\times$ & 4.29$\times$ & 4.17$\times$ & 4.08$\times$ & 4.83$\times$ \\
    \addlinespace[2pt]
    MATH-500 & 300 & tok/s & 38.63 & 97.20 & 135.77 & 125.29 & 115.60$^\dagger$ & \textbf{153.21} \\
     &  & Hit & --- & 90.22\% & 98.81\% & 98.46\% & 89.87\% & 99.55\% \\
     &  & Speedup & 1.00$\times$ & 2.52$\times$ & 3.51$\times$ & 3.24$\times$ & 2.99$\times$ & 3.97$\times$ \\
    \addlinespace[2pt]
    HumanEval & 164 & tok/s & 38.51 & 108.92 & 185.99 & 218.00 & 203.38$^\dagger$ & \textbf{224.70} \\
     &  & Hit & --- & 95.57\% & 99.05\% & 99.11\% & 95.13\% & 99.73\% \\
     &  & Speedup & 1.00$\times$ & 2.83$\times$ & 4.83$\times$ & 5.66$\times$ & 5.28$\times$ & 5.84$\times$ \\
    \addlinespace[2pt]
    MBPP & 300 & tok/s & 38.55 & 102.11 & 157.97 & 135.25 & 131.01$^\dagger$ & \textbf{181.83} \\
     &  & Hit & --- & 92.86\% & 99.03\% & 98.38\% & 92.65\% & 99.61\% \\
     &  & Speedup & 1.00$\times$ & 2.65$\times$ & 4.10$\times$ & 3.51$\times$ & 3.40$\times$ & 4.72$\times$ \\
    \addlinespace[2pt]
    BBH & 1,350 & tok/s & 38.58 & 100.59 & 168.76 & 169.96 & 154.85$^\dagger$ & \textbf{206.38} \\
     &  & Hit & --- & 92.14\% & 98.81\% & 98.72\% & 91.67\% & 99.64\% \\
     &  & Speedup & 1.00$\times$ & 2.61$\times$ & 4.37$\times$ & 4.41$\times$ & 4.01$\times$ & 5.35$\times$ \\
    \addlinespace[2pt]
    Spec-Bench & 560 & tok/s & 38.09 & 94.76 & 150.96 & 164.85 & 144.05$^\dagger$ & \textbf{175.27} \\
     &  & Hit & --- & 90.54\% & 98.56\% & 98.47\% & 90.20\% & 99.28\% \\
     &  & Speedup & 1.00$\times$ & 2.49$\times$ & 3.96$\times$ & 4.33$\times$ & 3.78$\times$ & 4.60$\times$ \\
    \midrule
    \multicolumn{9}{@{}l}{\textbf{Ouro-2.6B-Thinking}} \\
    \addlinespace[2pt]
    GSM8K & 300 & tok/s & 38.62 & 97.12 & 142.27 & 128.75 & 117.22$^\dagger$ & \textbf{161.91} \\
     &  & Hit & --- & 90.35\% & 98.96\% & 98.56\% & 90.24\% & 99.72\% \\
     &  & Speedup & 1.00$\times$ & 2.51$\times$ & 3.68$\times$ & 3.33$\times$ & 3.04$\times$ & 4.19$\times$ \\
    \addlinespace[2pt]
    MATH-500 & 300 & tok/s & 38.56 & 97.47 & 132.97 & 123.62 & 113.68$^\dagger$ & \textbf{152.93} \\
     &  & Hit & --- & 90.71\% & 98.90\% & 98.66\% & 90.63\% & 99.72\% \\
     &  & Speedup & 1.00$\times$ & 2.53$\times$ & 3.45$\times$ & 3.21$\times$ & 2.95$\times$ & 3.97$\times$ \\
    \addlinespace[2pt]
    HumanEval & 164 & tok/s & 38.48 & 107.33 & 180.35 & 214.91 & 175.72$^\dagger$ & \textbf{219.72} \\
     &  & Hit & --- & 95.12\% & 98.98\% & 99.03\% & 94.93\% & 99.70\% \\
     &  & Speedup & 1.00$\times$ & 2.79$\times$ & 4.69$\times$ & 5.59$\times$ & 4.57$\times$ & 5.71$\times$ \\
    \addlinespace[2pt]
    MBPP & 300 & tok/s & 38.47 & 92.60 & 131.63 & 118.21 & 107.22$^\dagger$ & \textbf{151.93} \\
     &  & Hit & --- & 88.63\% & 97.90\% & 97.54\% & 88.27\% & 99.25\% \\
     &  & Speedup & 1.00$\times$ & 2.41$\times$ & 3.42$\times$ & 3.07$\times$ & 2.79$\times$ & 3.95$\times$ \\
    \addlinespace[2pt]
    BBH & 1,350 & tok/s & 38.41 & 85.50 & 134.22 & 112.92 & 97.26$^\dagger$ & \textbf{155.56} \\
     &  & Hit & --- & 84.73\% & 97.93\% & 97.59\% & 84.50\% & 99.03\% \\
     &  & Speedup & 1.00$\times$ & 2.23$\times$ & 3.49$\times$ & 2.94$\times$ & 2.53$\times$ & 4.05$\times$ \\
    \addlinespace[2pt]
    Spec-Bench & 560 & tok/s & 37.90 & 75.34 & 109.53 & 100.70 & 84.15$^\dagger$ & \textbf{122.98} \\
     &  & Hit & --- & 79.60\% & 96.79\% & 96.73\% & 79.36\% & 98.11\% \\
     &  & Speedup & 1.00$\times$ & 1.99$\times$ & 2.89$\times$ & 2.66$\times$ & 2.22$\times$ & 3.24$\times$ \\
    \bottomrule
  \end{tabular*}
  \addtocounter{table}{-1}
  \renewcommand{\theHtable}{\thesection.\arabic{table}.part2}
  \captionof{table}{Per-dataset decoding results on RTX 4090 (continued, part 2 of 3). Metrics, sample counts, and markers follow Table~\ref{tab:perdataset}.}
\end{minipage}
\par\medskip
\begin{minipage}{\textwidth}
  \centering
  \includegraphics[width=\dimexpr(\textwidth-\columnsep)/2\relax]{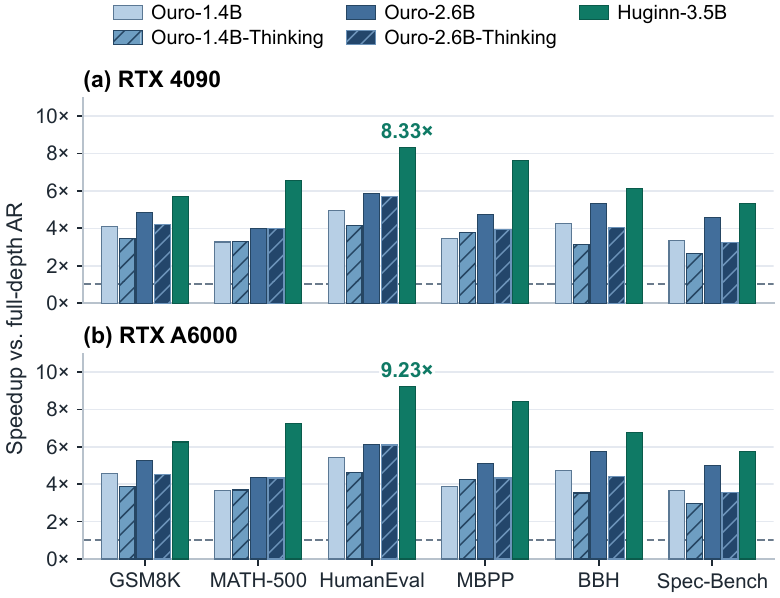}
  \captionof{figure}{Per-dataset speedup over same-model-GPU full-depth AR on (a)~RTX 4090 and
  (b)~RTX A6000. Shared vertical scale; dashed line: AR ($1\times$).}
  \label{fig:perdataset}
\end{minipage}
\end{minipage}
\end{table*}
\clearpage
\begin{table*}[p]
\begin{minipage}{\textwidth}
\captionsetup{hypcap=false}
\begin{minipage}{\textwidth}
  \centering
  \footnotesize
  \setlength{\tabcolsep}{3pt}
  \begin{tabular*}{\textwidth}{@{\extracolsep{\fill}}lrlrrrrrr@{}}
    \toprule
    \makebox[70pt][l]{\textbf{Dataset}} & \makebox[24pt][r]{\textbf{Gen.}} & \makebox[36pt][l]{\textbf{Metric}} & \makebox[44pt][r]{\textbf{AR}} & \makebox[44pt][r]{\textbf{WaveFront}} & \makebox[44pt][r]{\textbf{LoopFill}} & \makebox[44pt][r]{\textbf{LoopSkim}} & \makebox[44pt][r]{\textbf{CopyLoop}} & \makebox[44pt][r]{\textbf{CASS}} \\
    \midrule
    \multicolumn{9}{@{}l}{\textbf{Huginn-3.5B}} \\
    \addlinespace[2pt]
    GSM8K & 300 & tok/s & 8.33 & 19.94 & 33.67 & 38.88 & 32.46 & \textbf{47.45} \\
     &  & Hit & --- & 78.35\% & 93.71\% & 97.62\% & 91.27\% & 99.41\% \\
     &  & Speedup & 1.00$\times$ & 2.39$\times$ & 4.04$\times$ & 4.67$\times$ & 3.90$\times$ & 5.70$\times$ \\
    \addlinespace[2pt]
    MATH-500 & 300 & tok/s & 8.32 & 22.49 & 37.29 & 47.46 & 37.87 & \textbf{54.77} \\
     &  & Hit & --- & 82.57\% & 94.66\% & 98.50\% & 93.59\% & 99.64\% \\
     &  & Speedup & 1.00$\times$ & 2.70$\times$ & 4.48$\times$ & 5.71$\times$ & 4.55$\times$ & 6.58$\times$ \\
    \addlinespace[2pt]
    HumanEval & 164 & tok/s & 8.30 & 28.88 & 45.65 & 64.18 & 50.32 & \textbf{69.20} \\
     &  & Hit & --- & 89.89\% & 96.52\% & 98.93\% & 95.53\% & 99.73\% \\
     &  & Speedup & 1.00$\times$ & 3.48$\times$ & 5.50$\times$ & 7.73$\times$ & 6.06$\times$ & 8.33$\times$ \\
    \addlinespace[2pt]
    MBPP & 300 & tok/s & 8.30 & 26.59 & 41.55 & 58.76 & 46.40 & \textbf{63.31} \\
     &  & Hit & --- & 87.68\% & 95.73\% & 98.25\% & 94.35\% & 99.44\% \\
     &  & Speedup & 1.00$\times$ & 3.20$\times$ & 5.00$\times$ & 7.08$\times$ & 5.59$\times$ & 7.62$\times$ \\
    \addlinespace[2pt]
    BBH & 1,350 & tok/s & 8.31 & 20.94 & 35.62 & 42.33 & 34.83 & \textbf{51.07} \\
     &  & Hit & --- & 80.32\% & 94.25\% & 97.28\% & 90.80\% & 99.26\% \\
     &  & Speedup & 1.00$\times$ & 2.52$\times$ & 4.29$\times$ & 5.09$\times$ & 4.19$\times$ & 6.14$\times$ \\
    \addlinespace[2pt]
    Spec-Bench & 560 & tok/s & 8.29 & 19.44 & 31.41 & 38.58 & 31.12 & \textbf{44.00} \\
     &  & Hit & --- & 78.17\% & 92.49\% & 97.54\% & 90.10\% & 99.27\% \\
     &  & Speedup & 1.00$\times$ & 2.34$\times$ & 3.79$\times$ & 4.65$\times$ & 3.75$\times$ & 5.31$\times$ \\
    \bottomrule
  \end{tabular*}
  \addtocounter{table}{-1}
  \renewcommand{\theHtable}{\thesection.\arabic{table}.part3}
  \captionof{table}{Per-dataset decoding results on RTX 4090 (continued, part 3 of 3). Metrics, sample counts, and markers follow Table~\ref{tab:perdataset}.}
\end{minipage}
\par\smallskip
\begin{minipage}{\textwidth}
  \centering
  \footnotesize
  \setlength{\tabcolsep}{4pt}
  \begin{tabular}{llcccccc}
    \toprule
    \textbf{Model} & \textbf{Panel} & \textbf{AR} & \textbf{WaveFront} & \textbf{LoopFill} & \textbf{LoopSkim} & \textbf{CopyLoop} & \textbf{CASS (Ours)} \\
    \midrule
        Ouro-1.4B & Main Suite & 0.250 & 0.725 & 1.395 & 1.165 & 1.033$^\dagger$ & \textbf{1.559} \\
    Ouro-1.4B & Spec-Bench & 0.250 & 0.661 & 1.185 & 1.065 & 0.897$^\dagger$ & \textbf{1.270} \\
    \addlinespace[1pt]
    Ouro-1.4B-Thinking & Main Suite & 0.250 & 0.635 & 1.160 & 0.891 & 0.748$^\dagger$ & \textbf{1.283} \\
    Ouro-1.4B-Thinking & Spec-Bench & 0.250 & 0.546 & 0.925 & 0.762 & 0.613$^\dagger$ & \textbf{1.000} \\
    \addlinespace[1pt]
    Ouro-2.6B & Main Suite & 0.250 & 0.805 & 1.525 & 1.295 & 1.222$^\dagger$ & \textbf{1.731} \\
    Ouro-2.6B & Spec-Bench & 0.250 & 0.771 & 1.441 & 1.396 & 1.235$^\dagger$ & \textbf{1.595} \\
    \addlinespace[1pt]
    Ouro-2.6B-Thinking & Main Suite & 0.250 & 0.717 & 1.301 & 0.985 & 0.861$^\dagger$ & \textbf{1.455} \\
    Ouro-2.6B-Thinking & Spec-Bench & 0.250 & 0.617 & 1.053 & 0.848 & 0.705$^\dagger$ & \textbf{1.136} \\
    \addlinespace[1pt]
    Huginn-3.5B & Main Suite & 0.031 & 0.110 & 0.200 & 0.236 & 0.167 & \textbf{0.296} \\
    Huginn-3.5B & Spec-Bench & 0.031 & 0.097 & 0.168 & 0.197 & 0.139 & \textbf{0.235} \\
    \bottomrule
  \end{tabular}
  \captionof{table}{Tokens per recurrent call ($N/C$) corresponding to Table~\ref{tab:main} on Main Suite and Spec-Bench (RTX 4090). Bold marks the highest $N/C$ per row; $^\dagger$ denotes CopyLoop's original backend.}
  \label{tab:nc}
\end{minipage}
\par\smallskip
\begin{minipage}{\textwidth}
  \centering
  \footnotesize
  \setlength{\tabcolsep}{4pt}
  \begin{tabular*}{\textwidth}{@{\extracolsep{\fill}}llrrrrr@{}}
    \toprule
    \textbf{Dataset} & \textbf{Metric} & \textbf{Ouro-1.4B} &
    \shortstack{\textbf{Ouro-1.4B}\\\textbf{Thinking}} & \textbf{Ouro-2.6B} &
    \shortstack{\textbf{Ouro-2.6B}\\\textbf{Thinking}} & \textbf{Huginn-3.5B} \\
    \midrule
    GSM8K & tok/s & 246.27 & 206.71 & 143.87 & 124.07 & 35.30 \\
     & Hit & 99.60\% & 98.99\% & 99.79\% & 99.71\% & 99.44\% \\
     & Speedup & 4.59$\times$ & 3.87$\times$ & 5.27$\times$ & 4.54$\times$ & 6.26$\times$ \\
    \addlinespace[1pt]
    MATH-500 & tok/s & 195.95 & 197.15 & 118.28 & 118.19 & 40.82 \\
     & Hit & 98.82\% & 98.99\% & 99.55\% & 99.71\% & 99.62\% \\
     & Speedup & 3.66$\times$ & 3.69$\times$ & 4.35$\times$ & 4.33$\times$ & 7.25$\times$ \\
    \addlinespace[1pt]
    HumanEval & tok/s & 290.39 & 246.09 & 166.45 & 166.03 & 51.88 \\
     & Hit & 99.56\% & 99.11\% & 99.74\% & 99.72\% & 99.71\% \\
     & Speedup & 5.44$\times$ & 4.61$\times$ & 6.13$\times$ & 6.10$\times$ & 9.23$\times$ \\
    \addlinespace[1pt]
    MBPP & tok/s & 206.56 & 227.14 & 138.65 & 117.81 & 47.44 \\
     & Hit & 99.01\% & 98.67\% & 99.61\% & 99.16\% & 99.49\% \\
     & Speedup & 3.87$\times$ & 4.27$\times$ & 5.10$\times$ & 4.33$\times$ & 8.44$\times$ \\
    \addlinespace[1pt]
    BBH & tok/s & 253.05 & 187.72 & 156.35 & 119.94 & 38.15 \\
     & Hit & 99.15\% & 97.40\% & 99.64\% & 99.07\% & 99.26\% \\
     & Speedup & 4.74$\times$ & 3.53$\times$ & 5.75$\times$ & 4.41$\times$ & 6.79$\times$ \\
    \addlinespace[1pt]
    Spec-Bench & tok/s & 193.57 & 154.54 & 133.97 & 94.92 & 32.45 \\
     & Hit & 98.04\% & 95.73\% & 99.35\% & 98.13\% & 99.21\% \\
     & Speedup & 3.68$\times$ & 2.95$\times$ & 4.99$\times$ & 3.56$\times$ & 5.77$\times$ \\
    \bottomrule
  \end{tabular*}
  \captionof{table}{Per-dataset decoding results for CASS on RTX A6000 for Main Suite and Spec-Bench. Each dataset has rows for throughput (tok/s), final-verification candidate hit rate (Hit), and speedup over dedicated same-model-GPU full-depth AR. Sample counts match Table~\ref{tab:perdataset}.}
  \label{tab:a6000}
\end{minipage}
\end{minipage}
\end{table*}
\clearpage
\twocolumn[{
\begin{minipage}{\textwidth}
\captionsetup{hypcap=false}
\begin{minipage}{\textwidth}
  \centering
  \footnotesize
  \setlength{\tabcolsep}{4pt}
  \begin{tabular}{lcccc}
    \toprule
    \textbf{Model} & \shortstack{\textbf{Retained /}\\\textbf{total problems}} & \shortstack{\textbf{LoopSkim}\\\textbf{(token/s)}} & \shortstack{\textbf{CASS}\\\textbf{(token/s)}} & \shortstack{\textbf{vs.}\\\textbf{LoopSkim}} \\
    \midrule
    Ouro-1.4B-Thinking & 33/60 & \textbf{153.04} & 150.34 & $-$1.77\% \\
    Ouro-2.6B-Thinking & 38/60 & 110.48 & \textbf{117.03} & \textbf{+5.92\%} \\
    \bottomrule
  \end{tabular}
  \captionof{table}{AIME 2024/2025 throughput on RTX 4090, measured on the common non-repetitive subset for CASS and LoopSkim within each model. A problem is excluded from both methods if either output contains $\ge$3 consecutive exact token-level repetitions totaling $\ge$1,024 tokens. Bold marks the higher throughput per model.}
  \label{tab:aime}
\end{minipage}
\par\medskip
\begin{minipage}{\textwidth}
  \centering
  \footnotesize
  \setlength{\tabcolsep}{5pt}
  \begin{tabular}{lrrrr}
    \toprule
    \textbf{Model} & \shortstack{\textbf{Jointly}\\\textbf{completed}} & \textbf{AR} & \textbf{CASS} & $\boldsymbol{\Delta}$ \\
    \midrule
    Ouro-1.4B-Thinking & 19/60 & 84.21\% & \textbf{89.47\%} & +5.26 pp \\
    Ouro-2.6B-Thinking & 32/60 & 84.38\% & \textbf{93.75\%} & +9.38 pp \\
    \bottomrule
  \end{tabular}
  \captionof{table}{AIME 2024/2025 long-reasoning quality on RTX 4090. Conditional accuracy is computed only over problems for which both full-depth AR and CASS complete reasoning within the generation cap. The common-completion counts are out of 60 problems. $\Delta$ is the change in percentage points (pp) before rounding.}
  \label{tab:aime-quality}
\end{minipage}

\end{minipage}
}]

\textbf{AIME filtering protocol.} Extended greedy generation with the Ouro Thinking checkpoints can produce long periodic token sequences. Once a repeated pattern is established, suffix retrieval can repeatedly recover the same continuation, making decoding performance sensitive to the duration of repetition.

We identify sustained repetition using a token-level criterion of at least three consecutive exact repetitions spanning at least 1,024 tokens in total, after removing trailing EOS tokens. The criterion is applied symmetrically to both methods. Each comparison uses the same set of problems for which neither method exhibits sustained repetition.
\par
The comparison is insensitive to the repetition threshold: lowering it to 512 tokens leaves the subsets unchanged, while raising
it to 2,048 tokens gives $-0.49$\% (34 problems) and $+$6.13\% (39 problems).

\paragraph{Lossless verification and BF16 numerical drift.}
Algorithmically, CASS is strictly lossless under greedy decoding because every committed token is verified by a full-depth ($D$) argmax readout. To separate algorithmic equivalence from low-precision floating-point noise, we evaluate Ouro-1.4B ($D{=}4$) and Huginn-3.5B ($D{=}32$) against full-depth greedy AR in FP32 (weights and KV caches, with TF32 disabled) on 50 stratified Main Suite requests (10 each from GSM8K, MATH-500, HumanEval, MBPP, and BBH) under identical stopping rules on both RTX 4090 and RTX A6000.
\par\newpage
Across all four model--GPU combinations, CASS achieves \textbf{50/50 (100\%) exact token-for-token sequence match} with full-depth AR (200/200 pairs total), confirming that reversible subtree pausing, re-rooting, and in-batch causal KV stitching introduce no algorithmic or implementation errors. In standard BF16 inference, executing variable batch widths across CUDA Graph buckets changes low-level GEMM and attention reduction orders relative to width-1 AR. Because floating-point addition is non-associative and BF16 has only 7 mantissa bits, ULP-level rounding differences accumulate across recurrent iterations and can occasionally invert near-tie argmax logits, leading to downstream autoregressive divergence; this reflects standard low-precision numerical drift under variable batch widths rather than lossy decoding.

\paragraph{Long-horizon reasoning quality.}
Table~\ref{tab:aime-quality} complements FP32 sequence matching with an
end-task quality comparison on AIME 2024/2025. On jointly completed
problems, CASS improves conditional accuracy by 5.26 and 9.38 percentage
points on the two Thinking models, respectively. These results show no
observed accuracy degradation on the common-completion subsets.

\FloatBarrier
\clearpage

\section{Single-Step Counterfactuals and Controlled Ablations}
\label{app:causal}
\setcounter{table}{0}
\setcounter{figure}{0}

\begin{table}[H]
{\centering\footnotesize
\setlength{\tabcolsep}{1.6pt}
\begin{tabular}{@{}lrrrr@{}}
    \toprule
    \textbf{Model} & \shortstack{\textbf{Total}\\\textbf{pairs}} & \shortstack{\textbf{Exact}\\\textbf{pairs}} & \shortstack{\textbf{Time saved}\\\textbf{(ms)}} & \shortstack{\textbf{95\% CI}\\\textbf{(ms)}} \\
    \midrule
        Ouro-1.4B & 15,459 & 12,227 & \textbf{+0.417} & [+0.296, +0.545] \\
    Huginn-3.5B & 84,838 & 65,835 & \textbf{+4.341} & [+1.435, +7.315] \\
    \bottomrule
  \end{tabular}
  \caption{Single-step counterfactual mean cumulative CUDA Graph time saved over main-chain-only execution on exact-output intervention pairs (holdout panel, RTX 4090; 95\% request-clustered bootstrap CI).}
  \label{tab:counterfactual}
\par}
\end{table}

\textbf{Output-matched replay.} A single scheduling intervention can change subsequent batch widths and floating-point execution, potentially producing different autoregressive continuations. Comparing cumulative runtime across different continuations would introduce variation in output length, token content, and subsequent speculation opportunities. We therefore restrict this analysis to pairs with identical generated token sequences.

The replay measures the execution-time effect of an individual allocation decision under matched outputs. End-to-end comparisons in Tables~\ref{tab:main} and~\ref{tab:staticwidth} independently evaluate throughput across all requests without this matching restriction.

\medskip
\textbf{Where the savings arise.} Among exact-output pairs, the number of
subsequent calls stays unchanged in 80.3\% of Ouro interventions and
53.7\% of Huginn interventions. Skipping calls is thus one way to save
time. The cumulative measure also captures changes in the cost of calls
that still execute.

\newpage

\begin{table}[H]
{\centering\footnotesize
\setlength{\tabcolsep}{2pt}
\begin{tabular}{@{}l l r r r@{}}
\toprule
\shortstack[l]{\textbf{Model /}\\\textbf{GPU}} & \textbf{Metric} & \shortstack{\textbf{Static}\\\textbf{Max-Width}} & \textbf{CASS} & $\boldsymbol{\Delta}$ \\
\midrule
Ouro-1.4B & tok/s & 294.86 & \textbf{297.92} & +1.04\% \\
RTX 4090 & Real Work & 2.525 & \textbf{1.522} & \textbf{$-$39.7\%} \\
\addlinespace[3pt]
Huginn-3.5B & tok/s & 52.22 & \textbf{54.69} & \textbf{+4.73\%} \\
RTX 4090 & Real Work & 2.502 & \textbf{1.479} & \textbf{$-$40.9\%} \\
\addlinespace[3pt]
Ouro-1.4B & tok/s & 212.23 & \textbf{220.70} & +3.99\% \\
RTX A6000 & Real Work & 2.530 & \textbf{1.529} & \textbf{$-$39.6\%} \\
\addlinespace[3pt]
Huginn-3.5B & tok/s & 39.31 & \textbf{39.83} & +1.32\% \\
RTX A6000 & Real Work & 2.447 & \textbf{1.520} & \textbf{$-$37.9\%} \\
\bottomrule
\end{tabular}
  \caption{Compute efficiency against brute-force maximum-width execution (Static W17 for Ouro-1.4B; Static W32 for Huginn-3.5B) across all 160 holdout requests on both GPUs. All four settings report means over three rotated runs. Relative changes use the static-width arm as denominator.}
  \label{tab:staticwidth}
\par}
\end{table}

\textbf{Brute-force parallelism reference.} Table~\ref{tab:staticwidth} uses static maximum-width execution to expose the compute cost of pursuing parallelism without cost-aware admission. W17/W32 sets a brute-force upper bound on batch width within each model's configuration; actual occupancy still depends on candidate availability and causal readiness. With spare GPU capacity under single-request decoding, wide batches can already deliver high throughput. The comparison therefore asks how much computation CASS can remove while matching or exceeding that speed.

\textbf{Higher speed with substantially less work.} Across all four settings (and all 12/12 individual rotated runs), CASS reduces real Core Work by 37.9\%--40.9\% while outperforming static maximum-width throughput. On RTX 4090, CASS improves throughput by 1.04\% on Ouro (0.91\%--1.29\% per run) and 4.73\% on Huginn (4.62\%--4.90\% per card, saving 40.1\% Graph Work). On RTX A6000, throughput improves by 3.99\% on Ouro (2.94\%--5.55\% per run) and 1.32\% on Huginn (0.76\%--2.04\% per card). These results show that maximum-width execution spends substantially more computation for lower throughput, whereas cost-aware admission simultaneously cuts compute and lowers per-step latency.

\clearpage

\begin{table}[H]
{\centering\footnotesize
\setlength{\tabcolsep}{3pt}
\begin{tabular}{@{}p{1.9cm}p{2.65cm}p{2.65cm}@{}}
\toprule
\raggedright \textbf{Candidate Management Mechanism} & \raggedright \textbf{On-Demand\newline Delayed Retrieval} & \raggedright \textbf{Mid-Depth\newline Supplement D16} \tabularnewline
\midrule
\raggedright \textbf{Evaluation Scope} & \raggedright Ouro-1.4B $\cdot$ W17 $\cdot$ separate 160 reqs & \raggedright Huginn-3.5B $\cdot$ Main Suite $\cdot$ W32 \tabularnewline
\addlinespace[2pt]
\raggedright \textbf{Throughput (token/s)} & \raggedright 267.13 $\rightarrow$ \textbf{275.84} & \raggedright 48.71 $\rightarrow$ \textbf{50.50} \tabularnewline
\addlinespace[2pt]
\raggedright \textbf{Key Efficiency Metric} & \raggedright Shallow queries 127,137 $\rightarrow$ 73,238 ($-$42.4\%) & \raggedright $N/C$: 0.258 $\rightarrow$ 0.269 \tabularnewline
\addlinespace[2pt]
\raggedright \textbf{Gain} & \raggedright \textbf{+3.26\%} & \raggedright \textbf{+3.66\%} \tabularnewline
\bottomrule
\end{tabular}
  \caption{Controlled ablations of feedback-driven candidate management mechanisms (Section~\ref{subsec:candidate}), comparing each setting before and after enabling the mechanism under identical runtime and budget configurations.}
  \label{tab:candmgt}
\par}
\end{table}

\textbf{Ouro retrieval control.} We toggle immediate versus deferred
shallow retrieval on the W17 feedback-reuse executor, before adding
CASS's joint batch allocator. Both variants use a cap of eight queries per
call and the same separate 160-request sample, disjoint from the allocation
holdout in Tables~\ref{tab:allocation} and~\ref{tab:staticwidth}.

\textbf{Huginn D16 control.} We toggle candidate supplementation at
depth 16 on Main Suite with the W32 execution cap. Tokens per call ($N/C$)
measure how much progress each call makes, and throughput measures whether
that progress translates into faster decoding.

\newpage

\noindent\textbf{C. Scoring and Role-Cost Ablations (continued)}\par

\begin{table}[H]
{\centering\footnotesize
\setlength{\tabcolsep}{2pt}
\begin{tabular*}{\columnwidth}{@{\extracolsep{\fill}}rrrrr@{}}
\toprule
\multicolumn{5}{@{}l}{\textbf{Scoring / Cost Variant}} \\
\shortstack{\textbf{Throughput}\\\textbf{(token/s)}} & \shortstack{\textbf{Calls /}\\\textbf{Token}} & \shortstack{\textbf{Real Core}\\\textbf{Work} $\downarrow$} & \shortstack{\textbf{Graph Core}\\\textbf{Work} $\downarrow$} & \shortstack{\textbf{Decision}\\\textbf{Change}\\\textbf{Rate}} \\
\midrule
\multicolumn{5}{@{}l}{Reachability (w/o Terminal Mass)} \\
53.99 & 3.4111 & 1.5048 & 1.6883 & 65.68\% \\
\addlinespace[2pt]
\multicolumn{5}{@{}l}{Greedy Closure (w/o Joint Enum.)} \\
53.86 & 3.4327 & 1.4871 & 1.6397 & 6.12\% \\
\addlinespace[2pt]
\multicolumn{5}{@{}l}{Core-Only Cost (w/o Pre \& Coda)} \\
54.16 & 3.3679 & 1.4893 & 1.6453 & 11.64\% \\
\addlinespace[2pt]
\multicolumn{5}{@{}l}{No Role Cost ($\widehat{\Delta C}=0$)} \\
53.84 & 3.3711 & 1.4988 & 1.7062 & 20.45\% \\
\addlinespace[2pt]
\multicolumn{5}{@{}l}{\textbf{CASS (Complete Default)}} \\
\textbf{54.69} & 3.3708 & \textbf{1.4790} & \textbf{1.6358} & 0.00\% \\
\bottomrule
\end{tabular*}
  \caption{Huginn-3.5B ablations on 160 holdout requests. Configurations ran serially in rotated order on three dedicated RTX 4090s. Throughput is the three-GPU mean. Real and Graph Core Work normalize actual and padded rows by $DN$. Decision changes come from a separate replay of 96,743 states on the full CASS trajectory.}
  \label{tab:scoring}
\par}
\end{table}

\textbf{Scoring efficiency (Table~\ref{tab:scoring}).} The complete objective
wins on all three cards (0.90\%--1.65\% across variants). It saves
3.11\% and 4.13\% of Graph Core Work versus Reachability and No Role
Cost, compared with 1.71\% and 1.32\% in real work. The larger graph
savings show why pricing padded widths matters.

\textbf{Unified architecture support.} Ouro's $D=4$, every-round readout,
and exact width mapping couple Core/Coda row counts and limit depth
heterogeneity relative to Huginn's $D=32$ bucketed execution. One objective
supports both through their readout schedules and profiled role costs.

\clearpage
\twocolumn[{
\begin{minipage}{\textwidth}
\captionsetup{hypcap=false}
\section{Robustness and Online Scheduling Overhead}
\label{app:robustness}
\setcounter{table}{0}
\setcounter{figure}{0}
{\centering
  \includegraphics[width=\textwidth]{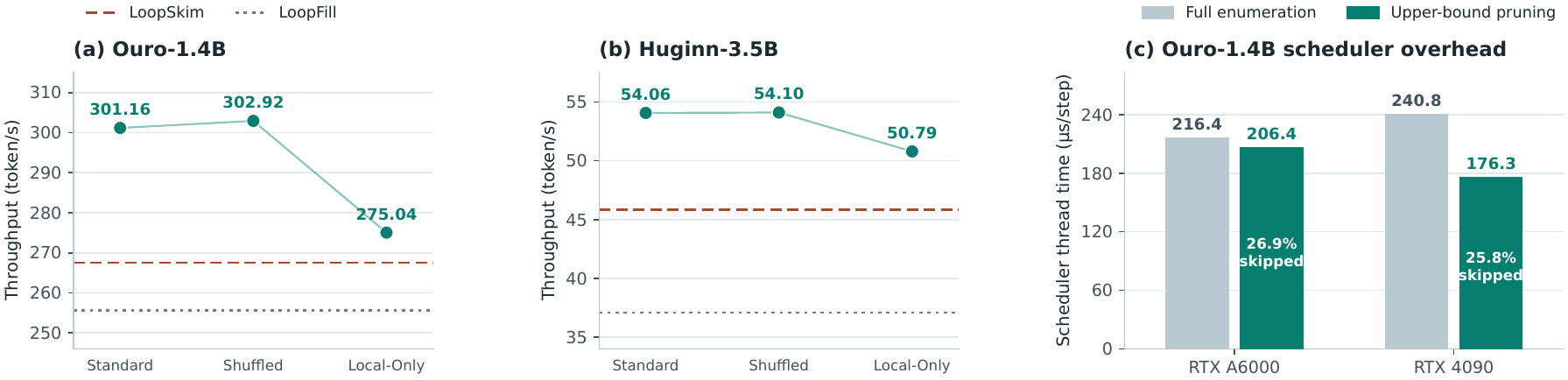}
  \captionof{figure}{Retrieval robustness and online scheduling overhead. (a)--(b)~Main
  Suite throughput under standard order, shuffled order, and local-only retrieval
  versus LoopFill (with cross-request retrieval) and LoopSkim (dashed lines).
  (c)~Ouro-1.4B scheduler thread time with and without lossless upper-bound
  pruning on both GPUs.}
  \label{fig:robustness}
\par}
\end{minipage}
}]
\textbf{Retrieval scope and request-order robustness.} On Main Suite
(Figure~\ref{fig:robustness}(a)--(b)), shuffling request order (seed 20261125)
shifts throughput by only $+$0.58\% (Ouro-1.4B) and $+$0.07\% (Huginn). Although
cross-request history supplies 43.6\% (Ouro) and 36.3\% (Huginn) of committed
retrieval nodes, restricting retrieval to the current request (Local-Only) still
yields 275.04 token/s (Ouro-1.4B) and 50.79 token/s (Huginn), outperforming
LoopFill (which retains cross-request retrieval) as well as LoopSkim.

\newpage

\textbf{Online scheduling overhead.} On Ouro-1.4B, 64-bit masks and lossless
pruning (Section~\ref{subsec:cost}) preserve full-enumeration decisions and
outputs on all holdout requests, while skipping 26.86\% (RTX A6000) and
25.80\% (RTX 4090) of evaluations (Figure~\ref{fig:robustness}(c)). On RTX
4090, scheduler time falls from 240.8 to 176.3~$\mu$s/step, or 3.4\% of the
5.20~ms step latency.

\end{document}